%% file: main.tex
\documentclass[11pt, a4paper, goog]{google}

\usepackage[authoryear, round]{natbib}
\usepackage{xurl}
\providecommand{\doi}[1]{doi: \href{https://doi.org/#1}{\nolinkurl{#1}}}
\usepackage{flafter}
\usepackage{float}
\usepackage{longtable}
\usepackage{tikz}
\usepackage{subcaption}
\usepackage{CJKutf8}
\uselogo{}

\paperurl{https://cirrus-agents.github.io/cirrus-search/}

\AddToHook{cmd/titlefont/after}{\fontsize{19.5}{21.5}\selectfont}
\title{Training at the Capability Frontier: Self-Improving Search Agents via Policy-Guided Task Synthesis}
\correspondingauthor{Siqi Miao (\href{mailto:siqi.miao@gatech.edu}{siqi.miao@gatech.edu})\\
  Project Website:~\href{\the\paperurl}{\the\paperurl}\\
  \textsuperscript{*}This work was done while 
  Siqi Miao was a Student Researcher at Google Cloud AI.}
\author[1,2,*]{Siqi Miao}
\author[2]{Xuehan Xiong}
\author[2]{Youbao Tang}
\author[2]{Bo Wu}
\author[1,3]{Pan Li}
\author[2]{Ting Yu}
\affil[1]{Georgia Institute of Technology}
\affil[2]{Google Cloud AI}
\affil[3]{Google Research}

\begin{abstract}
Search lets agents investigate questions beyond their training data by piecing together evidence across pages. Through post-training, agents can learn to retain findings over long searches, judge when the evidence supports an answer, and choose tools and queries to fill remaining gaps. Developing these skills, however, requires repeated, potentially costly searches and questions that remain challenging as the agent improves. We therefore train Cirrus-Search-35B from Qwen3.5-35B-A3B,
using the agent's own search attempts to refine the questions it trains on next.
To make these searches affordable, we build a local environment that approximates live web search over 645 million documents so the agent can train locally and generalize to live search tasks. During question synthesis, evidence graphs from hyperlinked Wikipedia articles supply the clues, and local searches reveal how difficult the questions are for the agent.
We propose two synthesis loops for different training stages: a high-throughput loop screens drafts in batches, while a verification-guided loop checks each clue against its source and searches for higher quality and difficulty.
We use easier questions from the first loop for a cold start with supervised fine-tuning (SFT), then use asynchronous reinforcement learning (RL) on harder questions. During RL, our outcome-gated reward credits only correct answers, based on how fully the final report covers graph-derived claims and how well context compression preserves those supported by the evidence gathered so far. On our internal evaluation set, the first RL round raises the score from 46.8\% after SFT to 69.6\%. After the updated policy guides further synthesis, a second RL round brings it to 73.1\%. On public benchmarks, Cirrus-Search-35B achieves 95.5\% on fixed-corpus BrowseComp-Plus. With live search, it scores 85.6\% on BrowseComp, 55.4\% on text-only Humanity's Last Exam with tools, and 88.0\% on DeepSearchQA, placing it among the leading search agents with at most 35B parameters. Its multi-agent configuration, Cirrus-Search-35B-M, further raises the three live scores to 89.1\%, 59.4\%, and 90.9\%, respectively, rivaling many frontier models.
\end{abstract}

\begin{document}
\maketitle

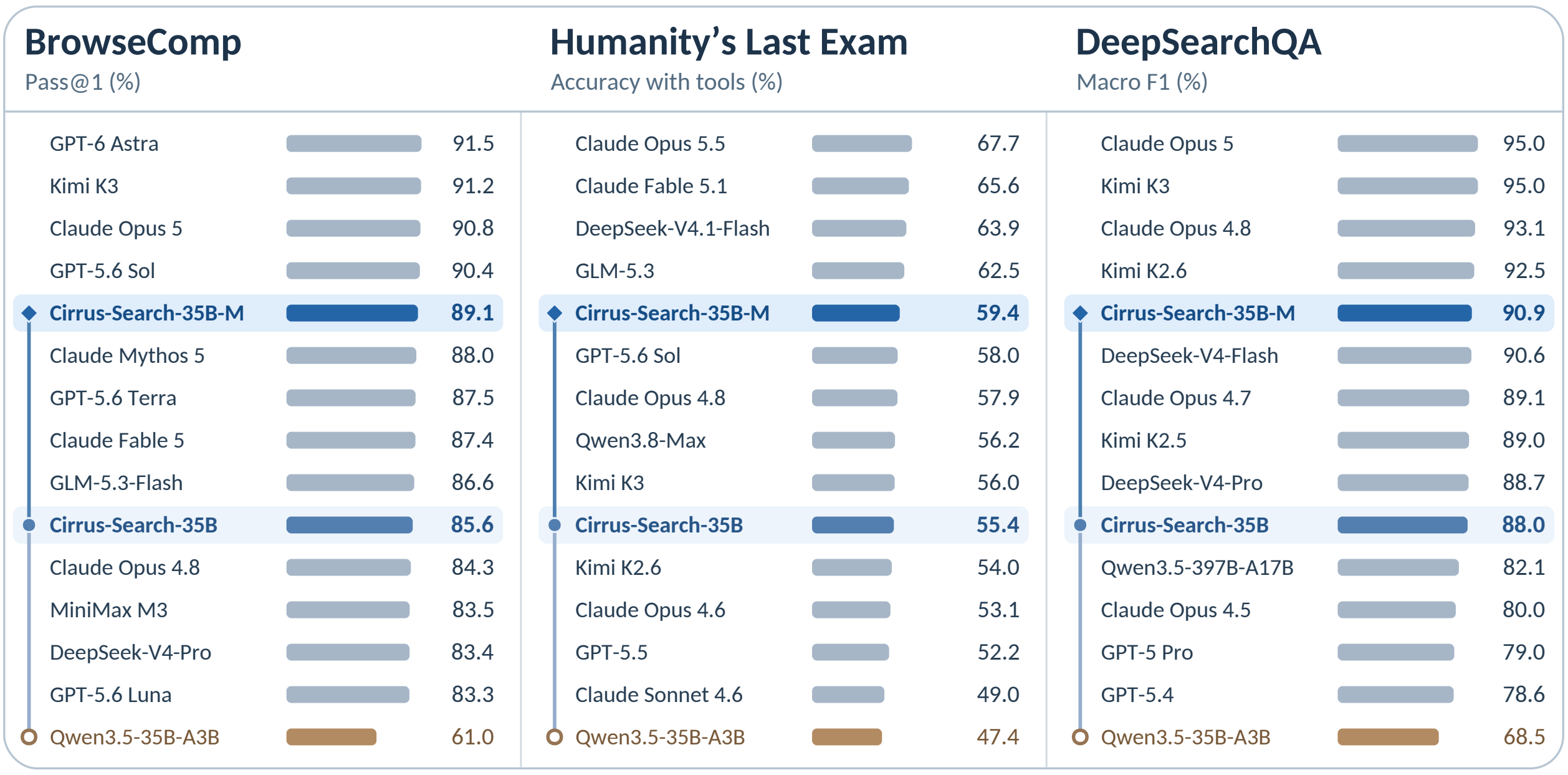
\begin{figure}[!b]
\vspace{-6mm}
\centering
\input{assets/search_benchmarks.tex}
\caption{Cirrus-Search-35B and Cirrus-Search-35B-M versus their Qwen3.5-35B-A3B base model and selected frontier models on BrowseComp, Humanity's Last Exam with tools, and DeepSearchQA.}
\label{fig:browsecomp-comparison}
\end{figure}

\clearpage
\section{Introduction}

Search is a fundamental capability of LLM agents, whose tasks often depend on information beyond what they learned during training~\citep{react}. For example, a coding agent searches a repository to locate an implementation and the code that calls it before making a change~\citep{sweagent}. A research agent might search internal experiment reports to see which approaches a team has already tried, then search the web for recent studies that address the remaining questions.
Through search, agents can obtain up-to-date information and task-specific context, along with verifiable evidence to support their decisions and actions.
Obtaining this evidence, however, requires a sequence of decisions in which each search result informs the next step. The agent must assess whether the available evidence supports an answer or a course of action and, where gaps remain, select the tools and queries best suited to address them~\citep{webgpt}.
When a question requires many rounds of search, the agent must also preserve earlier findings to decide which unresolved leads to pursue next, even when the full search history no longer fits in its context window~\citep{traverse}.

However, training a search agent to make these decisions poses three challenges. First, the agent needs an environment in which it can issue queries, inspect the results, and choose its next action in light of what it finds. 
These interactions are particularly difficult to scale with live web search: API fees can accumulate easily across rollouts, while request latency and limits on concurrent calls can block rollout collection. Both factors make it challenging to sustain large-scale training.
Second, suitable training questions are difficult to construct at scale. Each question must have a verifiable answer and still require sustained investigation by the current policy. 
Even a carefully designed question that draws on clues from several pages may admit a shortcut that is difficult to anticipate~\citep{min-etal-2019-compositional}, allowing the agent to reach the answer in just a few queries.
As the policy improves, a question's difficulty also changes. What once required a long search may become quick and reliable to solve, leaving little room for further learning~\citep{learnability}.
Conversely, failure to match the reference answer does not by itself establish that a question is difficult. The agent may have found another answer that satisfies every clue, revealing an ambiguity in the question.
These problems can go unnoticed when a question is judged from its wording and reference answer alone.
Third, long searches complicate both rollout collection and supervision during reinforcement learning. 
Specifically, because attempts can vary widely in length even on the same question, an update that requires a complete group of rollouts may have to wait for one unusually long search~\citep{areal}. Moreover, two searches can reach the same correct answer even if one verifies every constraint and the other stops as soon as a single clue points to the right candidate. If such shortcuts repeatedly earn full credit during training, the policy may learn to stop at the first plausible answer even on harder questions that require further investigation.
Compounding this issue, even when the agent continues searching, the accumulated results may exceed its context window before it has gathered enough evidence to determine whether the candidate satisfies all the constraints.

To address these challenges, we develop a local search environment, a framework for synthesizing multi-hop questions, and a training recipe in which the current policy guides the next round of task synthesis.
The environment supports search and page visits over roughly 645 million documents, with retrieval and snippets calibrated against live web search.
To synthesize questions, we first build evidence graphs from hyperlinked Wikipedia articles, with entities as nodes and factual relationships between them as edges.
Two synthesis loops then use these graphs to write questions by combining clues from different paths to the same reference answer.
The first loop prioritizes throughput and generates questions at scale, making it especially useful for building large supervised fine-tuning datasets.
The second, verification-guided loop checks each clue against its source and revises the question when any defects are detected. This loop requires more computation per question but yields higher-quality tasks, which are particularly valuable for reinforcement learning (RL) because flawed questions can reinforce poor search strategies.
To accommodate long searches during training, we develop an asynchronous RL recipe that lets the learner update on completed groups of rollouts while slower groups continue.
However, when designing the RL reward, we found that even carefully verified questions can admit unforeseen shortcuts when the agent has hundreds of millions of pages to search.
We therefore build a private checklist from the relationships used to write each question, retaining those needed to justify its answer~\citep{quest}. Even when a single clue points to the right candidate, the agent earns more credit for explaining in its final report how that candidate satisfies the remaining constraints in the question.
The same checklist also helps train the agent to compress its search history into notes as it approaches the context limit. The agent resumes its search from those notes and incurs a penalty if they omit any previously established claim on the checklist.
Yet, we also found that simply adding these two signals to the outcome reward allowed the policy to improve its auxiliary scores without improving answer accuracy. The final reward therefore applies both terms only to correct answers and assigns zero to every incorrect answer.
Combining these components, we train \textbf{Cirrus-Search-35B} by alternating task synthesis with policy updates to keep training questions near the policy's current capability frontier.

To track progress across training stages, we evaluate each checkpoint on the same internal evaluation set.
The score rises from 17.5\% for the base model (Qwen3.5-35B-A3B) to 46.8\% after supervised fine-tuning and 69.6\% after the first round of RL. After the updated policy guides a new round of task synthesis, continued RL on the refreshed questions brings the score to 73.1\%, a further gain of 3.5 percentage points (Figure~\ref{fig:sis-rl-rounds}b).
We also evaluate Cirrus-Search-35B on five popular public benchmarks. With live web search, following standard evaluation protocol of each benchmark, it achieves 85.6\% accuracy on BrowseComp~\citep{browsecomp}, 55.4\% accuracy on the text-only subset of Humanity's Last Exam (HLE) with tools~\citep{hle}, 88.0\% macro F1 on DeepSearchQA~\citep{deepsearchqa}, and 79.5\% item F1 on WideSearch~\citep{widesearch}. On the fixed corpus of BrowseComp-Plus~\citep{browsecompplus}, it achieves 95.5\% accuracy, exceeding the highest accuracy currently reported on the public leaderboard.
Taken together, these results place Cirrus-Search-35B among the state-of-the-art search agents with 35B parameters or fewer (Table~\ref{tab:search-agent-results}).
For test-time scaling, we develop \textbf{Cirrus-Search-35B-M}, a multi-agent configuration in which the same Cirrus-Search-35B checkpoint powers two search agents and a verifier that checks their findings. Compared with the frontier models in Figure~\ref{fig:browsecomp-comparison}, Cirrus-Search-35B-M achieves competitive results across all three benchmarks, scoring 89.1\% on BrowseComp, 59.4\% on HLE, and 90.9\% macro F1 on DeepSearchQA. A broader discussion of related work appears in Appendix~\ref{app:related-work}.

\begin{CJK*}{UTF8}{gbsn}
\section{A High-Fidelity Local Search Environment}
\label{sec:local-search}

\begin{figure}[H]
\centering
\renewcommand{\sfdefault}{lmss}
\input{assets/synthesis_loop_styles}
\input{assets/local_search_environment}
\caption{Illustration of the local search environment.}
\label{fig:local-search-environment}
\end{figure}
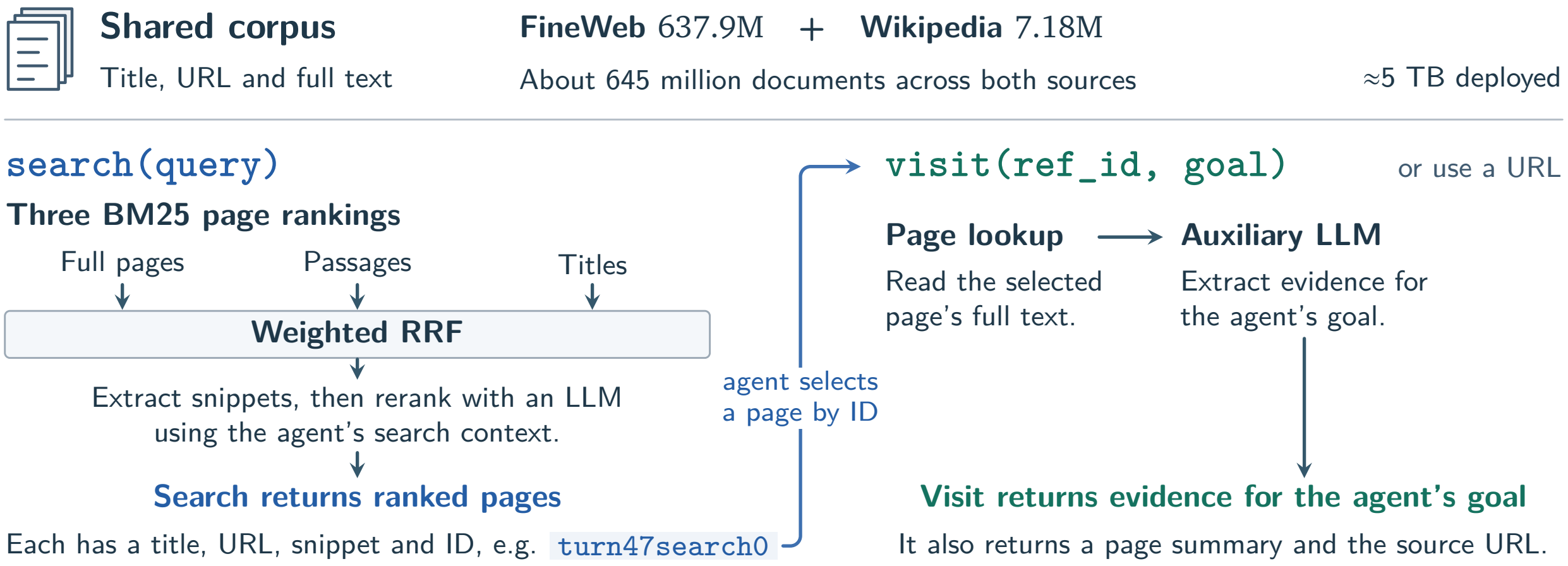

A single difficult task can require many searches and page visits before an agent gathers enough evidence to answer. Using live web APIs for these interactions becomes costly when we repeatedly run agents to validate and revise synthesized tasks, collect demonstrations, and sample rollouts for reinforcement learning. We estimate that collecting 50,000 rollouts of 200 agent steps each would cost over \$10,000 in search API fees alone. To avoid this recurring expense during model training, we built a local environment for search and page visits (Figure~\ref{fig:local-search-environment}). 
It is designed to serve as a proxy for live tools so that search strategies learned locally can transfer directly to the live evaluation setting.
The deployment of this local environment used approximately 5~TB of storage and served search calls during RL with a median latency of 2.5 seconds.
Appendix~\ref{app:local-search-tools-calibration} provides the tool specifications, model details, and calibration settings for local search.

\subsection{Agent Interface}

Our agent uses \texttt{search} and \texttt{visit} to gather evidence (Appendix Table~\ref{tab:search-agent-tools}). It selects pages based on the titles and snippets returned by \texttt{search}, then calls \texttt{visit} with a goal that specifies what information to extract from the selected pages~\citep{tongyidr}.
Each search result includes a short reference ID, which the agent passes to \texttt{visit} by default to avoid copying the full URL.
During local training, \texttt{search} queries the local index and \texttt{visit} reads the stored text of the selected pages. The agent uses the same interface during live evaluation, where \texttt{search} queries a web search service and \texttt{visit} fetches the selected pages directly from the web.

\subsection{Implementing \texttt{search} and \texttt{visit}}

\noindent\textbf{Corpus and Indexing.} The local corpus must be broad enough to return several plausible pages for a query, yet small enough to index and serve. We therefore combine FineWeb snapshots~\citep{fineweb} with English Wikipedia~\citep{enwiki20260501} to form a corpus of approximately 645 million documents.
Each page record stores the title, URL, and full text.
For search, we build three separate BM25 indexes over page titles, full pages, and overlapping passages drawn from each page. For visit, the environment looks up the page by its reference ID or URL and passes the stored text to an auxiliary LLM, which extracts evidence relevant to the agent's stated goal and summarizes the page.

\noindent\textbf{Query Syntax and Candidate Retrieval.} The \texttt{search} tool supports keywords, quoted phrases, and an optional \texttt{site:} filter (Appendix Table~\ref{tab:local-query-syntax}).
Given a query, \texttt{search} applies BM25~\citep{bm25} to each of the three indexes, searching full pages to match terms scattered across a document, passages to find pages through a single relevant section, and titles to locate pages about an entity named in the query.
The passage index returns passages rather than pages, so we convert its results into a page ranking by replacing each passage with its parent page and keeping only the first occurrence of each page.
Because raw BM25 scores can differ in scale across indexes, we combine the three page rankings using weighted reciprocal rank fusion~\citep{rrf}.
Each index contributes a score based on how highly it ranks page \(d\), and these contributions sum to \(\operatorname{RRF}(d)=\sum_{i\in I(d)} w_i/(k+r_i(d))\), where \(I(d)\) contains the indexes that retrieve \(d\), \(r_i(d)\) is its one-based position in the page ranking from index \(i\), \(w_i\) is the weight of that index, and \(k\) controls how quickly the contribution decreases with rank.

\Needspace{3\baselineskip}
\noindent\textbf{Snippet Extraction and Reranking.} For each candidate page, the local \texttt{search} tool extracts a short snippet that shows the query terms in context.
To locate the relevant passage, we score overlapping windows of page text with BM25. By default, we select the highest-scoring window. When a query contains quoted phrases, we restrict this choice to the windows that match the largest number of distinct quoted phrases.
In either case, we use the matching terms in the selected window to locate a contiguous excerpt, preserving complete sentences when space permits.
To further improve ranking quality and eliminate the distribution shift that would arise from using different final ranking rules in local and live search, we apply the same LLM reranker to the top \(n\) candidates returned by either backend.
The reranker orders these candidates using their titles, URLs, and snippets together with the original question, the current queries, and the agent's reasoning immediately before the search.
We ask the reranker to prioritize pages useful for the agent's next step, including those that help establish an intermediate clue.

\subsection{Calibration Against Live Search}
\label{sec:search-calibration}

We calibrate local search against live search by comparing which supporting pages are retrieved for the same query and how well the snippets from each system convey relevant evidence.
Across 3,923 held-out queries, the local retriever with rank fusion recovered 73.9\% of the annotated supporting pages returned by live search in its top ten before reranking, compared with 67.1\% for full-page BM25 alone.
For snippet quality, a frontier-scale LLM judged query relevance in a blind comparison of 500 matched query--URL pairs.
The judge preferred the local snippet in 48.5\% of non-tied comparisons, indicating a near-even split in preference.
Appendix Figure~\ref{fig:live-local-search-comparison} illustrates the retrieval and snippet comparisons for a single query.

\section{Building Evidence Graphs for Search Task Synthesis}
\label{sec:evidence-graphs}

\begin{figure}[H]
\centering
\renewcommand{\sfdefault}{lmss}
\input{assets/synthesis_loop_styles}
\input{assets/evidence_paths_overview}
\captionsetup{skip=5pt}
\caption{From hyperlinked web pages to an evidence graph.}
\label{fig:evidence-paths-overview}
\end{figure}
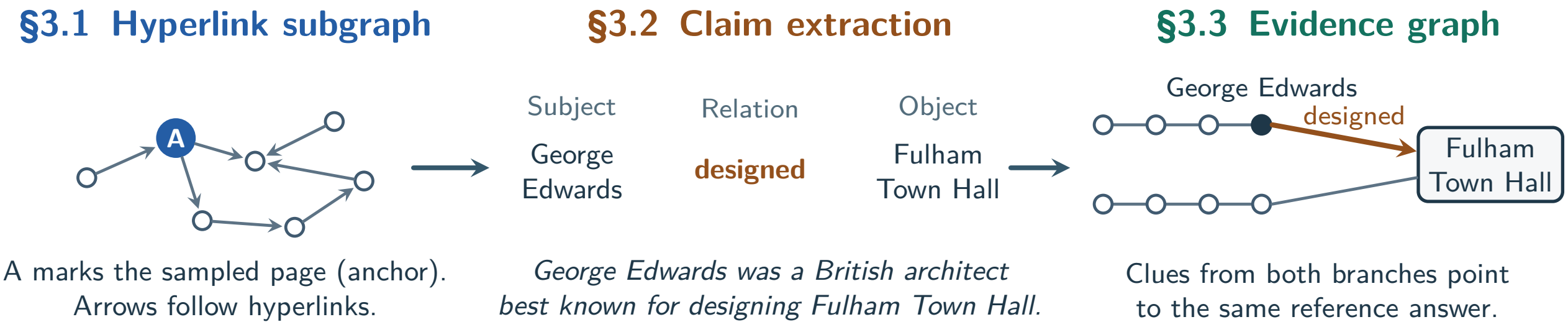

To train search agents in our local environment, we synthesize multi-hop questions that encourage them to follow leads across pages. To write such a question, we need to know how clues from different pages point to the same answer and which passages support each step. 
A hyperlink marks a possible step from one page to another, and the passage containing it can explain how their subjects are related. 
Figure~\ref{fig:evidence-paths-overview} illustrates how we build an \emph{evidence graph} from web pages connected by hyperlinks.
We first construct a \emph{hyperlink subgraph} around a sampled page, or \emph{anchor}, with web pages as nodes and hyperlinks as directed edges. We then extract factual claims from the passages surrounding these hyperlinks to identify relationships between the entities described by the pages. Based on these claims, we select an entity supported by claims from several pages as the reference answer and assemble the documented relationships into an evidence graph with paths from different starting entities to that answer. Once the evidence graphs are in place, we turn to question synthesis in Section~\ref{sec:policy-task-synthesis}, where we draw clues from selected paths in each graph to draft questions and use feedback from search attempts to guide revisions. The rest of this section describes how we build the graphs, with detailed settings in Appendix~\ref{app:wiki-sampling}.

\subsection{Constructing Hyperlink Subgraphs}
\label{sec:local-wikipedia-graphs}

To synthesize a multi-hop question, we need passages from different pages that jointly point to a common answer, but sampling pages independently from a large web corpus is unlikely to yield such passages.
Hyperlinks provide a natural way to identify related pages, yet operating on a web-scale hyperlink graph can be computationally expensive.
We therefore sample a set of pages and construct a hyperlink subgraph around each one to support subsequent question synthesis.
We refer to each sampled page as an \emph{anchor}, because it shapes both the scope of its subgraph and the range of questions that the subgraph can support.
In our experiments, we construct these subgraphs using pages and hyperlinks from a snapshot of English Wikipedia~\citep{enwiki20260501}.
Its broad subject coverage and rich hyperlink structure support the construction of diverse subgraphs, while its edited content provides a stable factual reference for checking proposed clues.
We retain only pages with sufficient text and hyperlinks with recoverable source passages, excluding disambiguation pages, highly connected hubs, and pages with unusually high traffic.

\begin{figure}[!htb]
\centering
\renewcommand{\sfdefault}{lmss}
\input{assets/synthesis_loop_styles}
\input{assets/wikipedia_neighborhood_workflow}
\caption{Anchor sampling, ego graph construction, and expansion along sampled paths.}
\label{fig:anchor-graph-construction}
\end{figure}
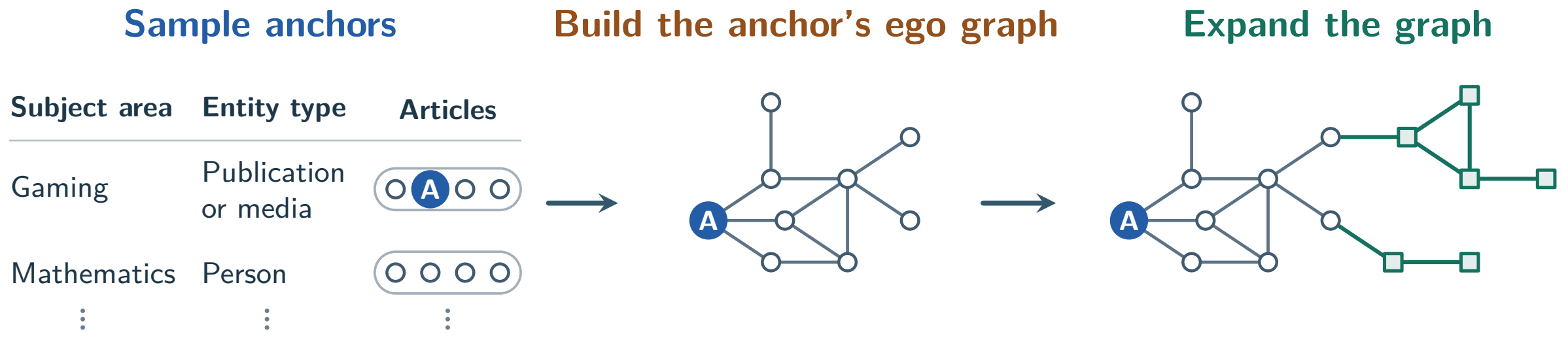

From this pool of eligible pages, we sample anchors, stratifying by subject area and entity type to balance topic coverage.
For each sampled anchor, a small expansion radius limits how far apart the pages providing clues can be, while increasing the radius by even a few hops can cause the subgraph to grow rapidly.
We therefore adopt a two-stage construction strategy (Figure~\ref{fig:anchor-graph-construction}).
We first follow incoming and outgoing hyperlinks to collect every eligible page within a chosen radius (e.g., three hops) of the anchor, forming an \emph{ego graph}.
To reach more distant pages without expanding every branch, we then selectively expand the ego graph by sampling paths that typically start near its boundary.
For each eligible hyperlink between the selected pages, we record the source page, the target page, and the passage containing the hyperlink.

\subsection{Extracting Factual Claims}
\label{sec:source-claims}

\begin{figure}[!htb]
\centering
\renewcommand{\sfdefault}{lmss}
\input{assets/synthesis_loop_styles}
\input{assets/passage_claim_extraction}
\caption{Illustration of two factual claims extracted from the same source passage.}
\label{fig:passage-claim-extraction}
\end{figure}
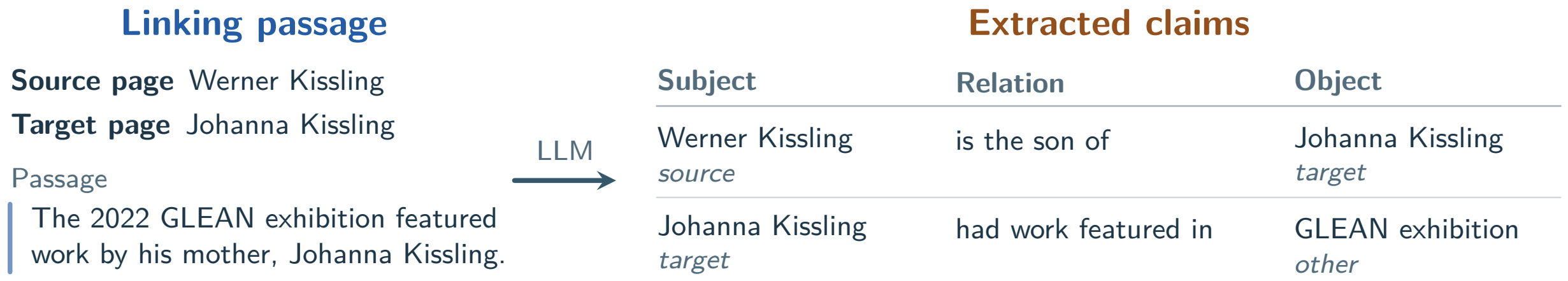

A hyperlink alone tells us little about how the entities described by the source and target pages are related.
We therefore ask an LLM to extract factual claims from the passages collected in Section~\ref{sec:local-wikipedia-graphs} and represent each claim as a subject--relation--object triple.
Since a passage may also contain claims involving other entities, the model labels the subject and object of each claim separately as \emph{source}, \emph{target}, or \emph{other} (Figure~\ref{fig:passage-claim-extraction}).
We discard only claims for which both are labeled \emph{other}, as claims involving just one of the two page entities can still provide additional clues to its identity.

\subsection{Constructing Evidence Graphs}
\label{sec:assembling-evidence-paths}

Using the claims extracted in Section~\ref{sec:source-claims}, we convert each hyperlink subgraph into a directed graph whose nodes represent the entities described by the corresponding pages.
For each hyperlink, we retain an edge from the source entity to the target entity only if a claim in the surrounding passage documents a relationship between them.
We exclude entities whose pages are too short, heavily visited, or highly connected and require each candidate answer to have incoming edges from multiple distinct nodes to give the question writer greater flexibility in selecting and combining different chains of evidence.
Since several entities within the same hyperlink subgraph may satisfy these criteria, we can select multiple reference answers from one subgraph and synthesize a different question for each.

\begin{figure}[!htb]
\centering
\renewcommand{\sfdefault}{lmss}
\input{assets/synthesis_loop_styles}
\input{assets/fulham_evidence_paths}
\caption{Illustration of an evidence graph. Dashes mark supporting context for intermediate entities.}
\label{fig:fulham-evidence-graph}
\end{figure}
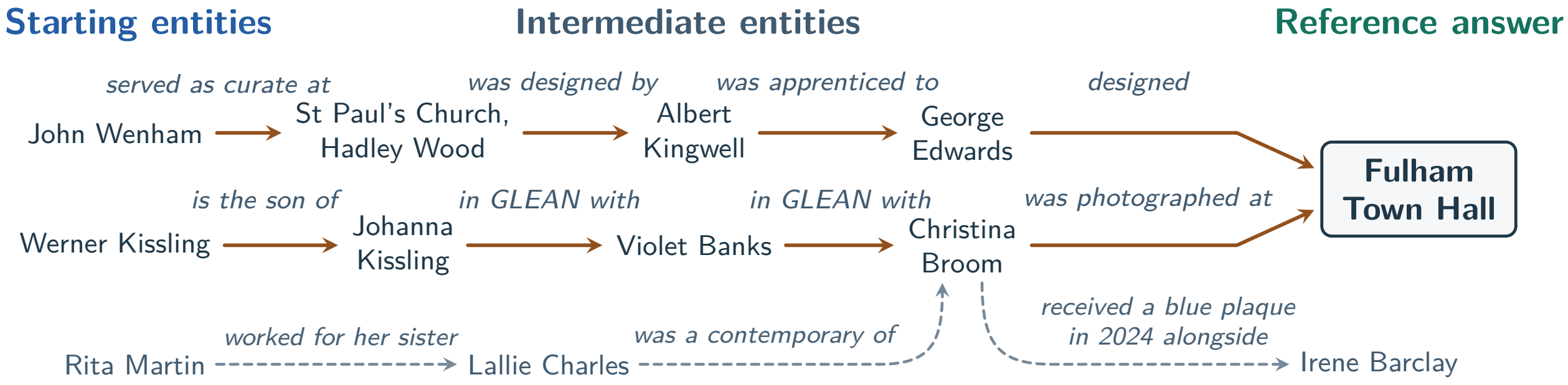

For each selected answer, we construct an evidence graph by tracing incoming edges backward to identify paths leading to it from different starting entities (Figure~\ref{fig:fulham-evidence-graph}).
Since paths that converge early can supply many of the same clues, we favor paths with few shared edges and sample a mix of path lengths to obtain distinct lines of evidence originating at different distances from the answer.
However, naming intermediate entities directly in a question can allow the search agent to skip the steps needed to identify them.
We therefore expand the graph around these entities, using claims from neighboring pages as supporting context to help the question writer describe them indirectly.

\section{Search Task Synthesis Loops}
\label{sec:policy-task-synthesis}

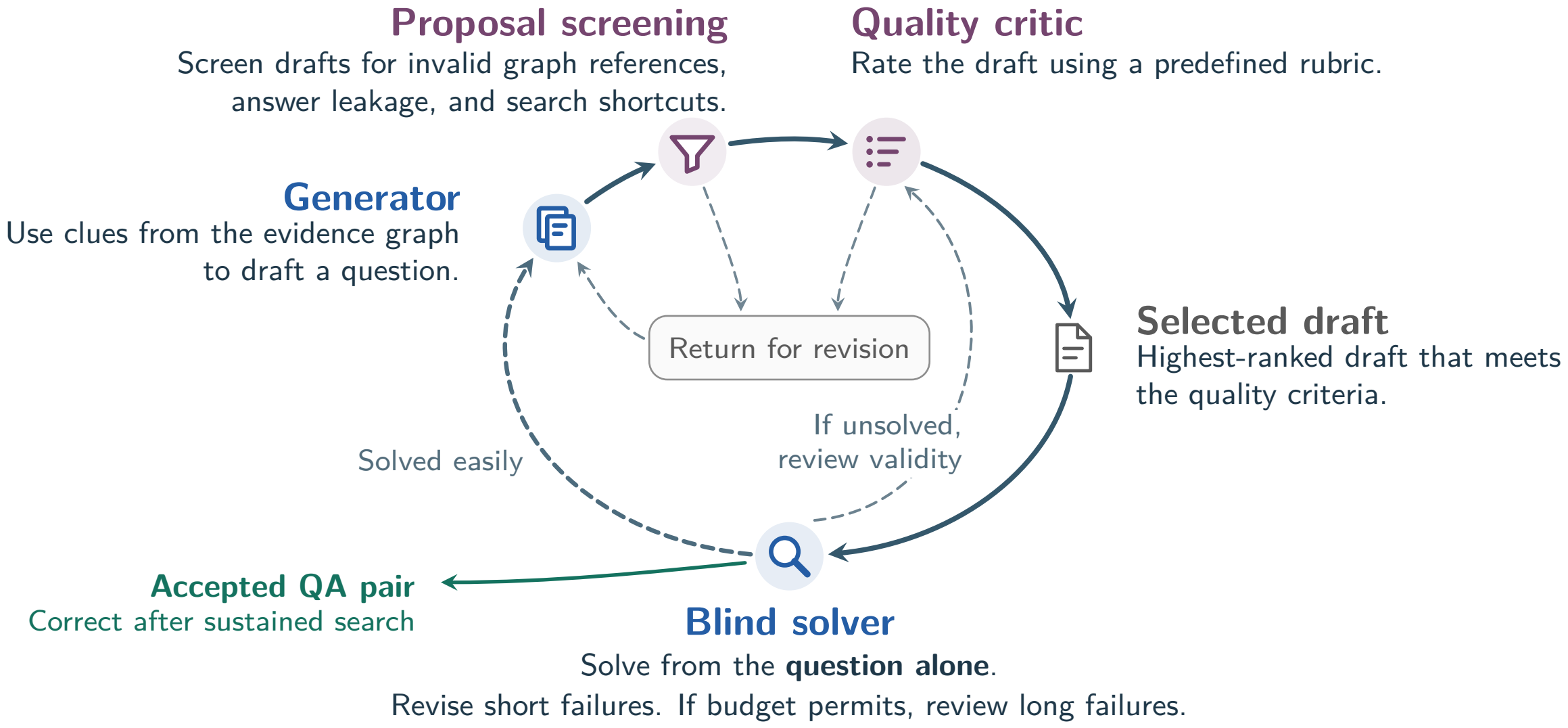
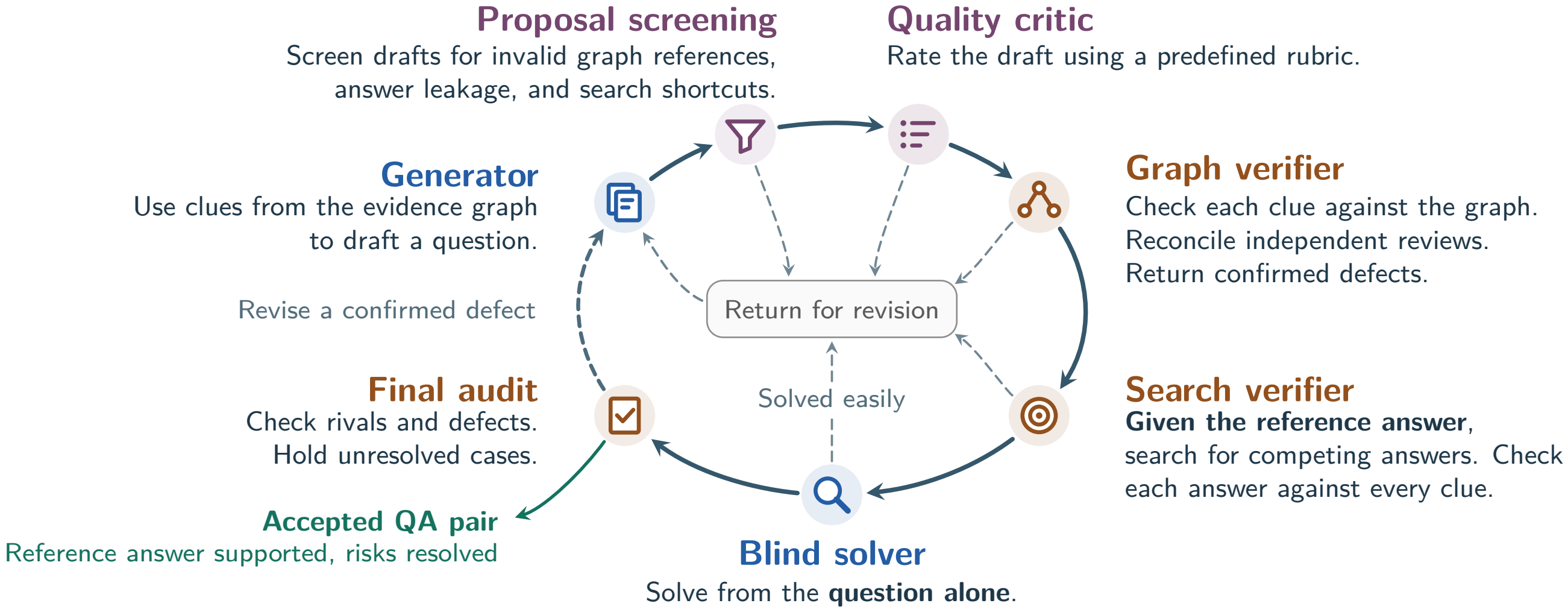
\begin{figure}[!t]
  \centering
  \renewcommand{\sfdefault}{lmss}
  \input{assets/synthesis_loop_styles}
  \captionsetup[subfigure]{font=small,labelsep=space,justification=centering,skip=1pt,hypcap=true}
  \captionsetup[figure]{skip=4pt}
  \nointerlineskip\hbox{%
    \begin{subfigure}{\linewidth}
      \centering
      \input{assets/loop_a_overview}\par
      \caption{High-throughput task synthesis loop}
      \label{fig:synthesis-loop-a}
    \end{subfigure}%
  }
  \vskip 3pt
  \nointerlineskip\hbox to \linewidth{\hfil\color{black!30}\rule{0.78\linewidth}{0.45pt}\hfil}
  \vskip 10pt
  \nointerlineskip\hbox{%
    \begin{subfigure}{\linewidth}
      \centering
      \input{assets/loop_b_overview}\par
      \caption{Verification-guided task synthesis loop}
      \label{fig:synthesis-loop-b}
    \end{subfigure}%
  }
  \caption{Two loops for synthesizing multi-hop search questions.}
  \label{fig:search-task-synthesis-loops}
\end{figure}

From an evidence graph (Section~\ref{sec:evidence-graphs}), we can draft a question in one pass by combining clues that point to its reference answer. The draft alone, however, tells us little about whether a solver actually needs to connect those clues or whether another answer fits them just as well. We therefore test drafts in the local search environment (Section~\ref{sec:local-search}) and use feedback from search attempts to guide revisions. To obtain this feedback at scale, the high-throughput loop screens drafts in batches and sends at most one draft per batch to a blind solver (Figure~\ref{fig:synthesis-loop-a}). When question quality takes priority, the verification-guided loop examines each draft more closely, checking each clue against its source and searching for other answers that fit every clue (Figure~\ref{fig:synthesis-loop-b}). Appendix~\ref{app:synthesis-decisions} provides further details.

\subsection{High-Throughput Task Synthesis}
\label{sec:high-throughput-task-synthesis}

\noindent\textbf{Generator and proposal screening.} For each reference answer, the generator receives a text description of its evidence graph, including the starting pages, the claims along each path to the answer, and supporting context for intermediate entities. We ask it to draft several questions in one call, drawing on a different combination of clues for each. To make each draft's supporting evidence easy to trace, the generator records the path and starting-page IDs separately from the question text, and an automated check verifies that the cited paths exist and begin at the listed pages. To avoid spending model calls on questions with obvious shortcuts, we discard a draft if it names the reference answer directly or if the top results from simple BM25 queries based on the draft's wording mention the title of the answer page or one of its neighbors in the evidence graph.

\noindent\textbf{Quality critic and blind solver.} A blind search attempt provides a direct test of a draft, but running one for every question that passes screening would be costly. To reserve these attempts for promising questions, an LLM critic first reviews the drafts without using search tools. It compares each draft with the evidence graph and ranks the batch using a predefined rubric that includes writing quality, clue support, and constraint difficulty. If none qualifies, the generator uses the critic's feedback to draft the next batch. Otherwise, the blind solver receives only the question text of the highest-ranked qualifying draft and makes one attempt. An attempt with few tool calls prompts revision regardless of correctness, while a correct answer after sustained search leads us to accept the question. An unsuccessful attempt with many tool calls is harder to interpret because it may reflect either genuine difficulty or faulty clues. In such cases, the draft undergoes multiple independent reviews by the critic, and we set it aside for the verification-guided loop only if all reviews judge the question valid.

\subsection{Verification-Guided Task Synthesis}
\label{sec:verification-guided-task-synthesis}

A correct answer after sustained search can still mask a faulty clue. When drawing on several paths, the generator may attribute a fact to the wrong entity, yet the solver may ignore the faulty clue and still reach the reference answer from the remaining clues. In RL, the solver can earn credit for that answer even when the evidence contradicts one of the stated clues. The verification-guided loop therefore invests more computation in each draft, checking each clue against its source and testing whether another answer fits them all.

\noindent\textbf{Graph verifier and search verifier.} The graph verifier checks whether the passages in the evidence graph support each clue as the generator worded it in the question. In practice, several LLM reviewers independently check the draft against the evidence graph, and we combine their findings to catch unsupported or contradicted clues that a single reviewer might miss. When the review confirms a defect, the generator uses feedback explaining which clue is unsupported or contradicted and why to revise the question for another check. Even a draft that passes graph verification may admit another answer, since the graph contains only a subset of the pages an agent can search. We therefore pass the question and reference answer to a search verifier powered by a checkpoint from our search-agent training. Its prompt directs it to use \texttt{search} and \texttt{visit} to look for a clue the reference answer violates. If the evidence supports every clue, it then searches for a distinct answer that also satisfies them all. A confirmed contradiction or valid alternative prompts another revision, and the verifier rechecks any earlier alternative against the revised wording.

\noindent\textbf{Blind solver and final audit.} To test how much search the question requires, we give the blind solver only the question and allow a limited number of attempts. A single correct answer after sustained search passes the difficulty check, while a correct answer reached with few tool calls prompts revision. When the solver proposes a different answer, it may have overlooked a clue or found a genuine flaw in the question. The final audit therefore uses independent searches to check both answers against the clues as written. A valid alternative or a faulty clue sends the draft back to the generator for revision. If the audit confirms that only the reference answer fits, we keep the draft unchanged and run another blind attempt if any attempts remain.

\noindent\textbf{Comparison of the two loops.} In our experiments, the high-throughput loop produced roughly ten times as many accepted questions per hour as the verification-guided loop under the same compute budget. In a blind comparison of question quality, however, a frontier-scale language model preferred the verification-guided revisions over the original high-throughput questions in 94.1\% of pairs.

\section{Training Self-Improving Search Agents}
\label{sec:self-improving-policies}

We integrate the task synthesis loops introduced in Section~\ref{sec:policy-task-synthesis} with policy training to form a self-improvement loop (Figure~\ref{fig:policy-guided-training-loop}). Below, we first describe how the evolving policy guides task synthesis across training rounds. We then present our approach to supervised fine-tuning for a cold start, followed by reward design and asynchronous reinforcement learning for long-horizon search. \mbox{Appendix~\ref{app:training-settings-diagnostics}} provides further details on data preparation, training configurations, and optimization~diagnostics.

\subsection{Iterative Training with Policy-Guided Task Synthesis}
\label{sec:policy-guided-rounds}

\begin{figure}[H]
\centering
\renewcommand{\sfdefault}{lmss}
\input{assets/synthesis_loop_styles}
\captionsetup{position=bottom,skip=10pt}
\input{assets/policy_guided_training_loop}
\caption{The self-improvement loop for policy-guided task synthesis and training.}
\label{fig:policy-guided-training-loop}
\end{figure}
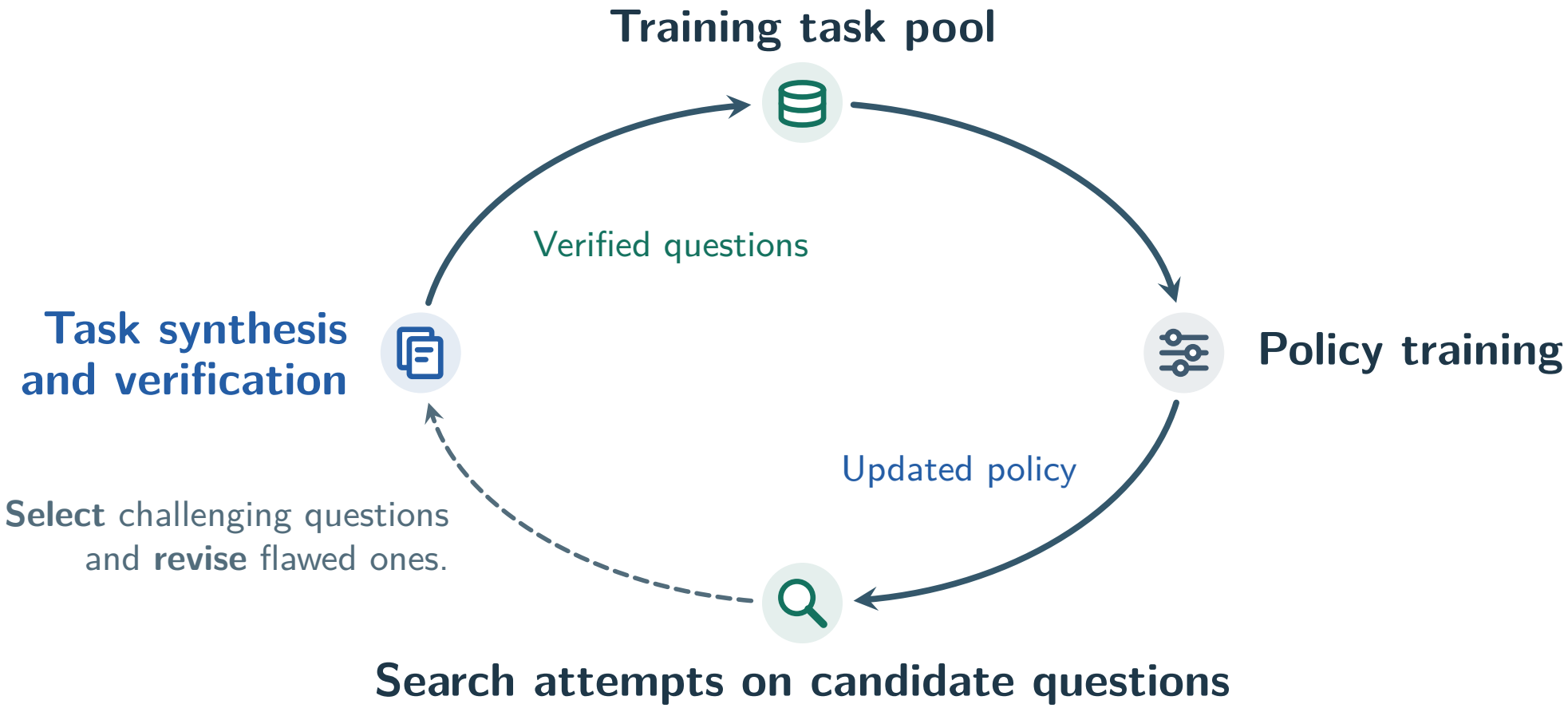

The synthesis loops in Section~\ref{sec:policy-task-synthesis} adapt training questions to a given search policy. As the policy improves through training, however, questions that once required sustained investigation may become easy to solve. To keep training tasks near the policy's evolving capability frontier, we alternate between task synthesis and policy training (Figure~\ref{fig:policy-guided-training-loop}). Specifically, the policy obtained from one round of training serves as the blind solver in the next round of task synthesis. Its search attempts help identify questions that remain challenging and can reveal unforeseen shortcuts or ambiguities in the clues. We use this feedback to select and refine candidate questions, then resume training from the same checkpoint on the resulting tasks.

The choice of synthesis loop depends on the training stage. For a supervised cold start, collecting a large number of successful teacher demonstrations takes priority. We therefore use the high-throughput loop to generate questions at scale for supervised fine-tuning (SFT). During reinforcement learning (RL), however, the reference answer and evidence graph of each question directly determine how the agent's search trajectories are rewarded. A faulty clue or an ambiguous question can therefore produce misleading training signals even when the agent conducts a thorough search. We thus switch to the verification-guided loop to construct more challenging and thoroughly verified questions for RL. For subsequent RL rounds, we refresh the training pool by revisiting previously unsolved questions and synthesizing new ones under the guidance of the updated policy.

\subsection{Supervised Fine-Tuning on Search Trajectories}
\label{sec:teacher-search-sft}

The primary goal of SFT is to familiarize the agent with our local search environment and equip it with the basic search skills needed for subsequent RL. At this stage, the scale and diversity of demonstrations take precedence over question difficulty, making the high-throughput synthesis loop particularly suitable. To capture different ways of solving the same question, we sample multiple independent trajectories from a teacher policy for each synthesized question, retaining only those that lead to correct answers.
A correct final answer, however, does not guarantee that every preceding action is worth imitating. We discard trajectories with excessive errors or unsuccessful recovery attempts and sample new ones for the same questions. Occasional mistakes followed by successful corrections are particularly valuable, as they demonstrate how to recover from errors using feedback from the environment. In such cases, we retain the erroneous action and the corresponding feedback in the interaction history but mask the erroneous action from the SFT loss.

\looseness=-1 As search results and page summaries accumulate, even a large context window can fill up before the agent has gathered sufficient evidence to answer. During demonstration collection, whenever the context length reaches a predefined threshold, the environment issues a compaction instruction to the teacher, asking it to write progress notes from which it can resume the search in a fresh context. To elicit high-quality compaction demonstrations, we use a separate frontier-scale language model to iteratively refine this instruction, guided by the teacher's answer accuracy on a subset of our internal evaluation set. The resulting prompt asks for established facts and their sources, candidate answers and the constraints checked for each, previous searches, and planned next steps.
Although these detailed instructions help elicit structured demonstrations, prescribing the content and format of every summary could constrain the agent's ability to develop its own compaction strategy during RL. We therefore replace them with a general request to write progress notes when constructing the SFT examples and retain the same request during RL.

\subsection{Asynchronous Reinforcement Learning for Long-Horizon Search}
\label{sec:async-search-rl}

After SFT, we refine the agent's search and compaction strategies with a variant of group relative policy optimization (GRPO, \citealp{deepseekmath}). For each question, the agent generates \(K\) independent trajectories that form a \emph{rollout group}. Each trajectory receives a single reward based on its final report and any compaction notes, and the policy is updated asynchronously using completed groups. Appendix~\ref{app:training-settings-diagnostics} provides implementation details on rollout collection and reward computation.

\subsubsection{Outcome-Gated Rewards for Final Reports and Compaction Notes}
\label{sec:search-trajectory-rewards}

The most straightforward way to reward a search trajectory is to assess whether the agent's final answer is correct. Yet two reports can reach the same correct answer while differing substantially in how well they justify it. For trajectories that involve context compaction, an outcome reward also provides no direct feedback on whether the resulting notes preserve relevant evidence. To address both limitations, we leverage the evidence graph used to synthesize each question to provide additional supervision for the final report and compaction notes.

\noindent\textbf{Constructing the Claim Checklist.} In both task synthesis loops (Section~\ref{sec:policy-task-synthesis}), the generator records which paths in the evidence graph it uses to draft each question. However, the generator may draw on only a subset of the claims along these paths. We therefore use LLMs to identify which claims from the selected paths and their supporting context are necessary to justify the reference answer. Together, these claims form a private checklist \(C\) for scoring trajectories on that question.

\noindent\textbf{Scoring Claim Coverage in Final Reports.} The checklist is designed to capture the claims that collectively establish how the reference answer satisfies all the constraints in the question. An agent may occasionally arrive at the correct answer by checking only a subset of these constraints. Consistently rewarding such successes with full credit, however, may encourage the agent to settle on the first plausible candidate, a strategy particularly prone to failure on harder questions where a single unchecked constraint can invalidate an otherwise convincing answer. We therefore encourage the agent to verify all constraints by rewarding more complete coverage of the checklist claims in its final report. To quantify this coverage, an LLM judge evaluates the report against the checklist \(C\) and identifies the subset \(M\subseteq C\) of claims missing from the report. We then compute the fraction of missed claims as \(Q=|M|/|C|\).

\noindent\textbf{Scoring Claim Retention in Compaction Notes.} A long search trajectory may require multiple rounds of context compaction. When compaction discards relevant findings, the agent may have to repeat earlier searches and page visits at considerable computational cost. On particularly challenging tasks, recovering lost evidence can itself fill the next context window, potentially preventing the agent from completing the task. To avoid such repeated work, we encourage the agent to preserve relevant findings across successive compactions. Consider a trajectory with \(T\) compactions. In practice, we found it difficult to reliably determine from the agent's intermediate reasoning which claims it had already established before each compaction. As a proxy, we use the set \(E_t\subseteq C\) of claims that can, in principle, be established at the \(t\)-th compaction from the notes produced at the \((t-1)\)-th compaction and the tool results collected since then. An LLM judge identifies \(E_t\) and the subset \(N_t\subseteq E_t\) preserved in the new notes. We define the trajectory-level compaction loss as
\[
L=
\begin{cases}
\displaystyle\frac{1}{T}\sum_{t=1}^{T}\frac{|E_t\setminus N_t|}{|C|}, & T>0,\\[4pt]
0, & T=0.
\end{cases}
\]
Normalizing by the full checklist size gives each lost claim the same weight across compactions, a design choice we found critical for stable training.

\noindent\textbf{Computing the Outcome-Gated Reward.} In practice, we found that when trained with a weighted sum of the three rewards, the policy could improve both auxiliary scores without a corresponding improvement in answer accuracy. To prioritize answer correctness, we therefore gate both auxiliary signals with the binary outcome reward \(Y\), determined by an LLM judge comparing the submitted answer with the reference answer. The resulting trajectory reward is
\[
R=Y\left(1-\lambda_Q Q-\lambda_L L\right),
\]
where \(\lambda_Q,\lambda_L\geq 0\) control the penalties for missed and lost claims, respectively. Since \(Q,L\in[0,1]\), choosing \(\lambda_Q+\lambda_L<1\) guarantees a strictly positive reward for correct answers and zero for incorrect ones. We further require \(\lambda_Q+\lambda_L<1/2\), under which the minimum reward gap between correct and incorrect answers exceeds the maximum gap between two correct answers. This keeps answer correctness the primary incentive while still rewarding improvements in claim coverage and retention.

\subsubsection{Asynchronous Policy Updates from Completed Rollout Groups}
\label{sec:async-rollout-groups}

Search trajectories can vary substantially in length and execution time, even for the same question. Under synchronous training, a small number of exceptionally long searches can therefore delay an entire policy update. While GRPO requires all trajectories within a rollout group to compute their relative advantages, different groups can be processed independently. We exploit this property to update the policy asynchronously using completed rollout groups while longer searches continue.

\noindent\looseness=-1 \textbf{Asynchronous Rollout Collection and Policy Updates.} To reduce idle time caused by long-running searches, we collect rollouts and compute gradients concurrently on separate GPU pools. Once all \(K\) trajectories for a question have been scored, dynamic sampling retains only groups with varying rewards and places them in a shared buffer. We begin accumulating gradients at fixed policy weights before a full training batch has been collected, drawing additional groups from the buffer as they complete. This allows groups launched at different times to contribute to the same update, avoiding the need to wait for the slowest searches from each batch of dispatched questions. Once the training batch is complete, we take a single optimizer step and resume unfinished searches under the updated policy.

\noindent\looseness=-1 \textbf{Controlling Policy Staleness.} With asynchronous training, a single search can span multiple policy updates, leading to varying degrees of policy staleness even within the same trajectory. To account for this variation, we assign each token an age of \(v-v_b\), where \(v\) is the current policy version and \(v_b\) is the policy version recorded for the model call that generated the token. Tokens exceeding a predefined age threshold remain in the search history but are excluded from the training loss. However, a token's age alone does not indicate how much its probability has changed since it was sampled. We therefore apply IcePop~\citep{icepop} to the set \(\mathcal{T}\) of remaining assistant tokens. For each \(t\in\mathcal{T}\), IcePop assigns a weight \(w_t=\rho_t\) if the importance ratio \(\rho_t=\pi_\theta(a_t\mid h_t)/\pi_b(a_t\mid h_t)\) falls within a predefined interval and \(w_t=0\) otherwise, where \(\pi_\theta\) and \(\pi_b\) denote the current and rollout policies, respectively.

\begin{figure}[!t]
\centering
\captionsetup{font=small,skip=4pt}
\includegraphics[width=\linewidth]{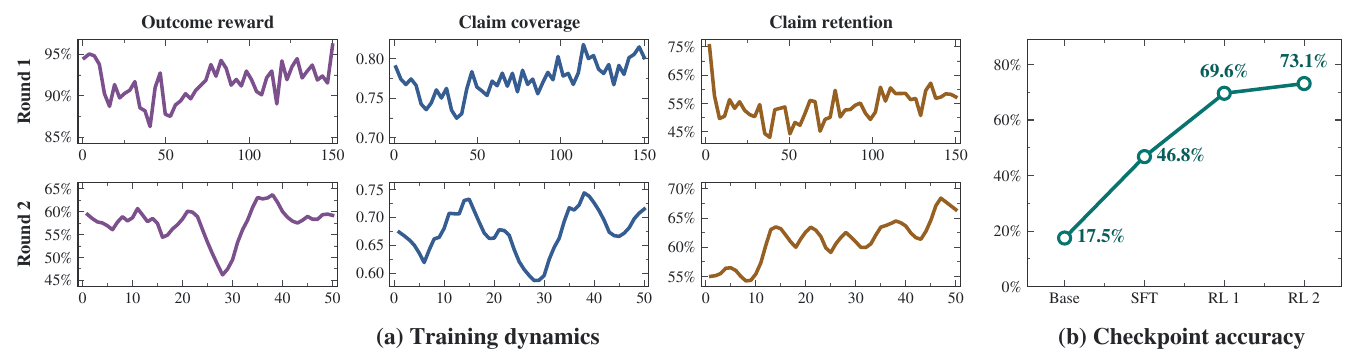}
\caption{Training dynamics during RL (a) and checkpoint accuracy on our internal evaluation set (b).}
\label{fig:sis-rl-rounds}
\end{figure}

\Needspace{4\baselineskip}
\noindent\textbf{Policy Optimization Objective.} For each token \(t\in\mathcal{T}\), we combine its IcePop weight \(w_t\) with the advantage of its trajectory relative to other attempts on the same question. Following Dr.~GRPO~\citep{drgrpo}, we center the rewards from Section~\ref{sec:search-trajectory-rewards} within each retained group of \(K\) trajectories without dividing by their standard deviation. The resulting advantage for trajectory \(i\) is
\[
A_i=R_i-\frac{1}{K}\sum_{j=1}^{K}R_j.
\]
Under our reward design, even when all trajectories in a group yield correct answers, differences in claim coverage and retention can still produce nonzero advantages. Each assistant token \(t\) in trajectory \(i\) inherits the same advantage, \(A_t=A_i\). With a single optimizer update per batch, our policy gradient is equivalent to that obtained by minimizing
\[
\mathcal{L}(\theta)
=-\frac{1}{|\mathcal{T}|}
\sum_{t\in\mathcal{T}}
\operatorname{sg}(w_t)\,A_t
\log\pi_\theta(a_t\mid h_t),
\]
where \(\operatorname{sg}(\cdot)\) denotes the stop-gradient operator.

\section{Experiments and Analysis}
\label{sec:search-evaluation}

In this section, we first examine how the agent improves across successive stages of policy-guided training, tracking both answer accuracy and its ability to cover and retain relevant claims during long searches. To assess how well the resulting policy generalizes beyond the local training environment, we then evaluate it on the fixed corpus of BrowseComp-Plus and on four live web search benchmarks. Appendix~\ref{app:training-settings-diagnostics} details the training setup, and Appendix~\ref{app:additional-live-results} reports additional results.

\begin{table}[!t]
\centering
\captionsetup{skip=4pt}
\renewcommand{\arraystretch}{0.94}
\caption{BrowseComp-Plus accuracy on the fixed corpus. Ranks follow the \href{https://tevatron-browsecomp-plus.hf.space/}{official leaderboard}.}
\label{tab:browsecomp-plus-results}
\small
\setlength{\tabcolsep}{4pt}
\begin{tabularx}{\linewidth}{@{}rl>{\raggedright\arraybackslash}Xr@{}}
\toprule
\textbf{Rank} & \textbf{Model} & \textbf{Retriever} & \textbf{Accuracy (\%)} \\
\midrule
1 & GPT-5 & Hybrid Qwen2-7B + Reason-ModernColBERT & 95.18 \\
2 & GLM-5.1-FP8 & Hybrid BM25 + Qwen3-Embed-8B & 90.72 \\
4 & GPT-5.5 & BM25 + Question's Gambit & 90.48 \\
9 & GPT-5 & Qwen3-Embed-8B & 84.58 \\
16 & oss-120b-high & Agent-ModernColBERT & 72.53 \\
18 & GPT-6-luna & BM25 (Marina) & 71.93 \\
21 & Tongyi-DeepResearch-30B-A3B & AgentIR-4B & 68.07 \\
28 & OpenResearcher & Qwen3-Embed-8B & 60.92 \\
\midrule
-- & \textbf{Cirrus-Search-35B} & BM25 & \textbf{95.54} \\
\bottomrule
\end{tabularx}
\end{table}

\begin{table}[!t]
\centering
\captionsetup{skip=4pt}
\renewcommand{\arraystretch}{0.94}
\caption{Live web search results (\%) for models up to 35B. HLE uses the text-only split with tools. The top three scores in each column are in bold, with \(\dagger\) marking first place and \(\ddagger\) second.}
\label{tab:search-agent-results}
\small
\setlength{\tabcolsep}{3pt}
\newcommand{\resultcell}[2]{\raisebox{1em}[0pt][0pt]{\hypertarget{#1}{}}#2}
\newcommand{\firstscore}[1]{\textbf{#1}\rlap{\kern.08em\textsuperscript{\(\dagger\)}}}
\newcommand{\secondscore}[1]{\textbf{#1}\rlap{\kern.08em\textsuperscript{\(\ddagger\)}}}
\begin{tabular*}{\linewidth}{@{\extracolsep{\fill}}lrrrrr@{\hspace{.55em}}}
\toprule
\textbf{System} & \textbf{Size} & \textbf{BrowseComp} & \textbf{HLE} & \textbf{DeepSearchQA} & \textbf{WideSearch} \\
\midrule
Qwen3.5-35B-A3B & 35B & 61.0 & 47.4 & 68.5 & 57.1 \\
MiroThinker-1.7-mini & 30B & 67.9 & 36.4 & -- & \textbf{73.3} \\
LEAD-RL (multi-agent) & 35B & 70.0 & 54.3 & 85.2 & -- \\
SearchArt-27B & 27B & 70.1 & -- & -- & 64.0 \\
Apodex-1.0-mini & 35B & 71.5 & 46.8 & 82.2 & -- \\
FORT-Searcher & 30B & 72.2 & -- & -- & -- \\
Traverse-35B & 35B & 72.8 & -- & 82.8 & 72.1 \\
Nex-N2-mini & 35B & 74.1 & 37.1 & 87.2 & 62.0 \\
Agents-A1 & 35B & 75.5 & 47.6 & -- & -- \\
BigBang-V1 & 35B & 76.5 & 50.3 & -- & -- \\
XYZ-Aquila-mini & 35B & 78.8 & 51.1 & \secondscore{89.5} & \firstscore{80.8} \\
Inkling 2 Mini & 26B & 79.0 & -- & 85.3 & -- \\
Sage-A1.5 & 35B & 81.7 & \textbf{55.1} & -- & -- \\
Iris-mini & 35B & 82.2 & 52.3 & 86.9 & -- \\
Nex-N2.5-mini & 35B & \textbf{83.4} & -- & -- & -- \\
\midrule
\textbf{Cirrus-Search-35B} & 35B & \resultcell{fig1-browsecomp-single}{\secondscore{85.6}} & \resultcell{fig1-hle-single}{\secondscore{55.4}} & \resultcell{fig1-deepsearchqa-single}{\textbf{88.0}} & \secondscore{79.5} \\
\textbf{Cirrus-Search-35B-M} & 35B & \resultcell{fig1-browsecomp-multi}{\firstscore{89.1}} & \resultcell{fig1-hle-multi}{\firstscore{59.4}} & \resultcell{fig1-deepsearchqa-multi}{\firstscore{90.9}} & -- \\
\bottomrule
\end{tabular*}
\end{table}

\subsection{Training Setup and Progress Across Stages}
\label{sec:search-rl-dynamics}

\noindent\textbf{Training Data.} We fine-tuned Qwen3.5-35B-A3B on successful teacher trajectories for questions generated by the high-throughput loop. The resulting checkpoint served as the blind solver in the verification-guided loop, helping us select and refine questions for the first round of RL. For round~2, we used the updated checkpoint to revisit previously unsolved questions and synthesize new ones from additional evidence graphs.

\begin{samepage}
\noindent\textbf{Asynchronous RL Configuration.} In both rounds, gradient accumulation began once eight rollout groups passed dynamic sampling, and each policy update used 32 groups. To increase the chance of sampling at least one correct answer on the harder questions in round~2, we doubled the number of rollouts per question from four to eight. The scheduler dispatched 32 questions at a time, up to four batches ahead of training in round~1 and two in round~2. This kept the maximum lead at 512 trajectories in both rounds. We also reduced the maximum token age from eight policy versions to four, keeping the IcePop interval fixed at \([0.2,5]\). Both rounds used \(\lambda_Q=0.2\) and \(\lambda_L=0.1\), giving greater weight to claim coverage than to retention while keeping their sum below \(1/2\).\par
\end{samepage}

\begin{samepage}
\noindent\textbf{RL Training Dynamics.} Figure~\ref{fig:sis-rl-rounds}a tracks outcome reward, claim coverage, and claim retention on the training rollouts at each policy update, with higher values indicating better performance across all three metrics. The early fluctuations in both rounds largely stem from asynchronous scheduling, as shorter searches on easier questions tend to finish first and dominate the earliest updates. Following the initial dip in round~1, all three metrics exhibited sustained upward trends, suggesting broad improvements in the agent's search capabilities. As training shifted to substantially harder questions in round~2, average claim retention rose the most, by about 6.5 percentage points, while claim coverage increased more modestly. These improvements may have enhanced the agent's ability to solve difficult questions requiring sustained investigation.\par
\end{samepage}

\noindent\looseness=-1 \textbf{Checkpoint Evaluation.} To assess whether these gains translated into higher accuracy on downstream search tasks, we evaluated the base model and each subsequent checkpoint on our internal evaluation set. As shown in Figure~\ref{fig:sis-rl-rounds}b, accuracy rose from 17.5\% for the base model to 46.8\% after SFT and 69.6\% after the first round of RL. After the updated policy guided another round of task synthesis, continued RL on the refreshed questions further improved accuracy to 73.1\%, a gain of 3.5 percentage points.

\subsection{Evaluation on Public Search Benchmarks}
\label{sec:inference-verification}

\begingroup
\linespread{.96}\selectfont
\setlength{\parskip}{.36\baselineskip}
\noindent\textbf{Evaluation Setup.} We evaluated the final RL checkpoint, \mbox{Cirrus-Search-35B}, on five public benchmarks using the same \texttt{search} and \texttt{visit} interface as in training. For BrowseComp-Plus~\citep{browsecompplus}, we used BM25 to search the official corpus. On the other four benchmarks, both tools accessed the live web. We filtered out sources such as Hugging Face dataset pages and Spaces to limit exposure to published answers. To study test-time scaling, we also evaluated a multi-agent configuration. \mbox{Cirrus-Search-35B-M} uses two searchers and one verifier, all powered by the same \mbox{Cirrus-Search-35B} checkpoint. Each searcher independently investigates the question and proposes a candidate answer. The verifier then compares the candidate answers and their supporting evidence, using \texttt{search} and \texttt{visit} as needed to determine which answer best satisfies the question's constraints.

\noindent\textbf{Fixed-Corpus Search.} \mbox{Cirrus-Search-35B} achieved 95.54\% accuracy on BrowseComp-Plus, surpassing the top-ranked system on the public leaderboard (Table~\ref{tab:browsecomp-plus-results}).

\begin{samepage}
\spaceskip=.22em plus .09em minus .06em
\noindent\looseness=-1 \textbf{Live Web Search.} From the base model to \mbox{Cirrus-Search-35B}, accuracy rose from 61.0\% to 85.6\% on BrowseComp~\citep{browsecomp} and from 47.4\% to 55.4\% on text-only Humanity's Last Exam (HLE) with tools~\citep{hle}. Both scores surpassed all listed baselines, suggesting strong transfer to live search (Table~\ref{tab:search-agent-results}). Our single agent, \mbox{Cirrus-Search-35B}, was also among the leading systems on DeepSearchQA~\citep{deepsearchqa} and WideSearch~\citep{widesearch}, ranking third and second, respectively. It nevertheless trailed XYZ-Aquila-mini by 1.5 macro F1 points on DeepSearchQA and 1.3 item F1 points on WideSearch. One possible explanation for both gaps is that we synthesized only single-answer questions, whereas both benchmarks include tasks that require agents to identify all items satisfying a set of constraints. Beyond this difference in task format, language may also contribute to the gap on WideSearch. Half of its questions are in Chinese, yet our fine-tuning data included no Chinese-language search tasks. Consistent with this hypothesis, item F1 was 9.97 points lower on Chinese questions (74.55\%) than on English ones (84.52\%). These observations suggest that extending our task synthesis to multi-answer questions and additional languages could further improve performance on both benchmarks. For \mbox{Cirrus-Search-35B-M}, we obtained scores of 89.1\% on BrowseComp, 59.4\% on HLE, and 90.9\% on DeepSearchQA, matching the performance of many frontier models on these benchmarks (Figure~\ref{fig:browsecomp-comparison}).\par
\end{samepage}
\endgroup

\section{Conclusion}
\label{sec:conclusion}

{\spaceskip=.22em plus .09em minus .06em
\looseness=-1 In this study, we present \mbox{Cirrus-Search-35B} and the policy-guided task synthesis framework we used to train it. As the policy improved, its own searches guided the selection and refinement of the questions it trained on next. The evidence graphs underlying these questions also provided supervision for retaining relevant findings during context compaction and justifying correct answers in the final report. On our internal evaluation set, accuracy rose from 17.5\% for the base model to 46.8\% after SFT, followed by 69.6\% and 73.1\% after the first and second rounds of RL, respectively, yielding an overall gain of 55.6 percentage points. With all post-training conducted in our local search environment, \mbox{Cirrus-Search-35B} generalized directly to live web search without further adaptation, placing it among the leading search agents with 35B parameters or fewer. Its multi-agent configuration, \mbox{Cirrus-Search-35B-M}, achieved overall scores comparable to those of many frontier models across evaluated benchmarks.\par}

\end{CJK*}

\bibliography{main}

\appendix
\input{appendix}

\end{document}

%% file: assets/search_benchmarks.tex
\begingroup
\setlength{\unitlength}{\dimexpr\linewidth/480\relax}
\def\scorebox#1#2{\phantom{\rule{#1\unitlength}{#2\unitlength}}}
\begin{picture}(480,235.24)
\put(0,0){\includegraphics[width=\linewidth]{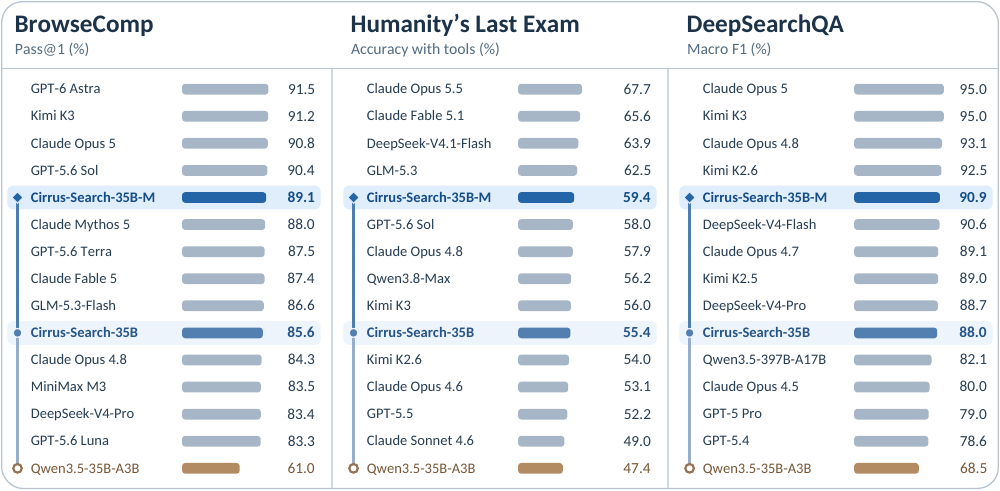}}%
\put(13.800,187.840){\href{https://huggingface.co/moonshotai/Kimi-K3.1-Pro\#3-evaluation-results}{\scorebox{71.000}{9.200}}}%
\put(13.800,174.840){\href{https://huggingface.co/moonshotai/Kimi-K3}{\scorebox{71.000}{9.200}}}%
\put(13.800,161.840){\href{https://assets.claude.com/c5fbac3f0b1280a933ebd26d3cb8bb9f5bdeaf48.pdf}{\scorebox{71.000}{9.200}}}%
\put(13.800,148.840){\href{https://openai.com/index/gpt-5-6/}{\scorebox{71.000}{9.200}}}%
\put(13.800,135.840){\hyperlink{fig1-browsecomp-multi}{\scorebox{71.000}{9.200}}}%
\put(13.800,122.840){\href{https://assets.claude.com/2f9323abbcc4abe219577539efe19a623c9ca2bd.pdf\#page=266}{\scorebox{71.000}{9.200}}}%
\put(13.800,109.840){\href{https://openai.com/index/gpt-5-6/}{\scorebox{71.000}{9.200}}}%
\put(13.800,96.840){\href{https://assets.claude.com/c5fbac3f0b1280a933ebd26d3cb8bb9f5bdeaf48.pdf\#page=148}{\scorebox{71.000}{9.200}}}%
\put(13.800,83.840){\href{https://research.nvidia.com/labs/nemotron/files/NVIDIA-Nemotron-3.5-Super-and-Lightning-Technical-Report.pdf\#page=23}{\scorebox{71.000}{9.200}}}%
\put(13.800,70.840){\hyperlink{fig1-browsecomp-single}{\scorebox{71.000}{9.200}}}%
\put(13.800,57.840){\href{https://openai.com/index/gpt-5-6/}{\scorebox{71.000}{9.200}}}%
\put(13.800,44.840){\href{https://www.minimax.io/models/text/m3}{\scorebox{71.000}{9.200}}}%
\put(13.800,31.840){\href{https://huggingface.co/deepseek-ai/DeepSeek-V4-Pro}{\scorebox{71.000}{9.200}}}%
\put(13.800,18.840){\href{https://openai.com/index/gpt-5-6/}{\scorebox{71.000}{9.200}}}%
\put(13.800,5.840){\href{https://huggingface.co/Qwen/Qwen3.5-35B-A3B}{\scorebox{71.000}{9.200}}}%
\put(175.100,187.840){\href{https://huggingface.co/moonshotai/Kimi-K3.1-Pro\#3-evaluation-results}{\scorebox{71.000}{9.200}}}%
\put(175.100,174.840){\href{https://huggingface.co/moonshotai/Kimi-K3.1-Pro\#3-evaluation-results}{\scorebox{71.000}{9.200}}}%
\put(175.100,161.840){\href{https://huggingface.co/deepseek-ai/DeepSeek-V4.1-Flash}{\scorebox{71.000}{9.200}}}%
\put(175.100,148.840){\href{https://huggingface.co/moonshotai/Kimi-K3.1-Pro\#3-evaluation-results}{\scorebox{71.000}{9.200}}}%
\put(175.100,135.840){\hyperlink{fig1-hle-multi}{\scorebox{71.000}{9.200}}}%
\put(175.100,122.840){\href{https://huggingface.co/moonshotai/Kimi-K3}{\scorebox{71.000}{9.200}}}%
\put(175.100,109.840){\href{https://huggingface.co/moonshotai/Kimi-K3}{\scorebox{71.000}{9.200}}}%
\put(175.100,96.840){\href{https://qwen.ai/blog?id=qwen3.8}{\scorebox{71.000}{9.200}}}%
\put(175.100,83.840){\href{https://huggingface.co/moonshotai/Kimi-K3}{\scorebox{71.000}{9.200}}}%
\put(175.100,70.840){\hyperlink{fig1-hle-single}{\scorebox{71.000}{9.200}}}%
\put(175.100,57.840){\href{https://huggingface.co/moonshotai/Kimi-K2.6\#3-evaluation-results}{\scorebox{71.000}{9.200}}}%
\put(175.100,44.840){\href{https://deepmind.google/models/model-cards/gemini-3-1-pro/}{\scorebox{71.000}{9.200}}}%
\put(175.100,31.840){\href{https://openai.com/index/introducing-gpt-5-5/}{\scorebox{71.000}{9.200}}}%
\put(175.100,18.840){\href{https://deepmind.google/models/model-cards/gemini-3-1-pro/}{\scorebox{71.000}{9.200}}}%
\put(175.100,5.840){\href{https://arxiv.org/html/2607.21461v1\#S5.T1}{\scorebox{71.000}{9.200}}}%
\put(336.400,187.840){\href{https://assets.claude.com/c5fbac3f0b1280a933ebd26d3cb8bb9f5bdeaf48.pdf\#page=161}{\scorebox{71.000}{9.200}}}%
\put(336.400,174.840){\href{https://huggingface.co/moonshotai/Kimi-K3}{\scorebox{71.000}{9.200}}}%
\put(336.400,161.840){\href{https://huggingface.co/moonshotai/Kimi-K3}{\scorebox{71.000}{9.200}}}%
\put(336.400,148.840){\href{https://huggingface.co/moonshotai/Kimi-K2.6\#3-evaluation-results}{\scorebox{71.000}{9.200}}}%
\put(336.400,135.840){\hyperlink{fig1-deepsearchqa-multi}{\scorebox{71.000}{9.200}}}%
\put(336.400,122.840){\href{https://huggingface.co/BAAI/AREX-2}{\scorebox{71.000}{9.200}}}%
\put(336.400,109.840){\href{https://assets.claude.com/037f06850df7fbe871e206dad004c3db5fd50340.pdf\#page=199}{\scorebox{71.000}{9.200}}}%
\put(336.400,96.840){\href{https://huggingface.co/moonshotai/Kimi-K2.6\#3-evaluation-results}{\scorebox{71.000}{9.200}}}%
\put(336.400,83.840){\href{https://arxiv.org/html/2607.21461v1\#S5.T1}{\scorebox{71.000}{9.200}}}%
\put(336.400,70.840){\hyperlink{fig1-deepsearchqa-single}{\scorebox{71.000}{9.200}}}%
\put(336.400,57.840){\href{https://arxiv.org/html/2607.21461v1\#S5.T1}{\scorebox{71.000}{9.200}}}%
\put(336.400,44.840){\href{https://assets.claude.com/78073f739564e986ff3e28522761a7a0b4484f84.pdf\#page=47}{\scorebox{71.000}{9.200}}}%
\put(336.400,31.840){\href{https://storage.googleapis.com/deepmind-media/DeepSearchQA/DeepSearchQA_benchmark_paper.pdf\#page=8}{\scorebox{71.000}{9.200}}}%
\put(336.400,18.840){\href{https://assets.claude.com/037f06850df7fbe871e206dad004c3db5fd50340.pdf\#page=199}{\scorebox{71.000}{9.200}}}%
\put(336.400,5.840){\href{https://arxiv.org/pdf/2609.37082\#page=7}{\scorebox{71.000}{9.200}}}%
\end{picture}%
\endgroup%

%% file: assets/synthesis_loop_styles.tex
\definecolor{qaInk}{HTML}{1E3748}
\definecolor{qaRoute}{HTML}{34576B}
\definecolor{qaFeedback}{HTML}{526C7B}
\definecolor{qaBlue}{HTML}{245DA5}
\definecolor{qaSlate}{HTML}{405A70}
\definecolor{qaCritic}{HTML}{75456F}
\colorlet{qaNeutral}{black!65}
\definecolor{qaAmber}{HTML}{93501C}
\definecolor{qaGreen}{HTML}{14725F}
\tikzset{
  synthesis loop/.style={x=1pt,y=1pt,>=stealth,line cap=round,line join=round},
  forward/.style={->,line width=1.45pt,draw=qaRoute},
  feedback/.style={->,line width=.85pt,densely dashed,draw=qaFeedback},
  role/.style={inner sep=0pt,font=\sffamily\bfseries\fontsize{11}{12}\selectfont},
  detail/.style={inner sep=0pt,text=qaInk,font=\sffamily\fontsize{8.6}{10.4}\selectfont},
  edge text/.style={inner sep=.8pt,fill=white,text=qaFeedback,font=\sffamily\fontsize{8.2}{9.3}\selectfont},
  outcome/.style={inner sep=1pt,font=\sffamily\bfseries\fontsize{9}{10.6}\selectfont},
  glyph/.style={line width=1.25pt},
  pics/qa generator/.default=qaBlue,
  pics/qa generator/.style={code={
    \begin{scope}[draw=#1]
      \fill[#1!12] (0,0) circle[radius=9.5pt];
      \draw[glyph,rounded corners=.65pt,fill=white] (-5,-3.5) rectangle (2.6,5.5);
      \draw[glyph,rounded corners=.65pt,fill=white] (-2.7,-5.6) rectangle (4.7,3.3);
      \draw[glyph] (-.8,.7) -- (2.4,.7);
      \draw[glyph] (-.8,-1.6) -- (1.2,-1.6);
    \end{scope}
  }},
  pics/qa screening/.default=qaSlate,
  pics/qa screening/.style={code={
    \begin{scope}[draw=#1]
      \fill[#1!10] (0,0) circle[radius=9.5pt];
      \draw[glyph,fill=white] (-5.7,4) -- (5.7,4) -- (1.4,-1.1)
        -- (1.4,-4.3) -- (-1.5,-5.5) -- (-1.5,-1.1) -- cycle;
    \end{scope}
  }},
  pics/qa critic/.default=qaAmber,
  pics/qa critic/.style={code={
    \begin{scope}[draw=#1]
      \fill[#1!13] (0,0) circle[radius=9.5pt];
      \foreach \level/\len in {3.5/4.8,0/2.8,-3.5/.6} {
        \fill[#1] (-4.7,\level) circle[radius=.9pt];
        \draw[glyph] (-2,\level) -- (\len,\level);
      }
    \end{scope}
  }},
  pics/qa search/.default=qaGreen,
  pics/qa search/.style={code={
    \begin{scope}[draw=#1]
      \fill[#1!11] (0,0) circle[radius=9.5pt];
      \draw[glyph,fill=white] (-1.3,1.3) circle[radius=3.8pt];
      \draw[draw=#1,line width=1.8pt] (1.4,-1.4) -- (5,-5);
    \end{scope}
  }},
  pics/qa graph/.style={code={
    \begin{scope}[draw=qaAmber]
      \fill[qaAmber!13] (0,0) circle[radius=9.5pt];
      \draw[glyph] (-4.5,-2.6) -- (0,4.5) -- (4.6,-2.6);
      \foreach \p in {(-4.5,-2.6),(0,4.5),(4.6,-2.6)}
        \draw[glyph,fill=white] \p circle[radius=1.65pt];
    \end{scope}
  }},
  pics/qa target check/.style={code={
    \begin{scope}[draw=qaAmber]
      \fill[qaAmber!12] (0,0) circle[radius=9.5pt];
      \draw[glyph,fill=white] (0,0) circle[radius=5.2pt];
      \draw[glyph] (0,0) circle[radius=2.8pt];
      \fill[qaAmber] (0,0) circle[radius=1pt];
    \end{scope}
  }},
  pics/qa review/.default=qaGreen,
  pics/qa review/.style={code={
    \begin{scope}[draw=#1]
      \fill[#1!11] (0,0) circle[radius=9.5pt];
      \draw[glyph,fill=white,rounded corners=.7pt] (-4.4,-5.3) rectangle (4.4,5.3);
      \draw[glyph] (-2.4,.1) -- (-.6,-1.8) -- (2.7,1.8);
    \end{scope}
  }}
}

\newcommand{\synthesisXRadius}{79}
\newcommand{\synthesisYRadius}{58}
\tikzset{paired synthesis routes/.style={
  forward/.append style={line width=1.4pt},
  feedback/.append style={line width=.75pt,draw=qaFeedback!85},
  outer return/.style={->,line width=1.22pt,draw=qaRoute!88,dash pattern=on 3.1pt off 2.2pt},
  fine return/.style={densely dashed,line width=.7pt,draw=qaFeedback!82}
}}
\newcommand{\synthesisArcGap}[1]{%
  deg(ifthenelse(abs(#1)<.01,8.0,10.8)/
  veclen(\synthesisXRadius*sin(#1),\synthesisYRadius*cos(#1)))}%
\newcommand{\synthesisRingArc}[3]{%
  \pgfmathsetmacro{\startAngle}{#2-\synthesisArcGap{#2}}%
  \pgfmathsetmacro{\endAngle}{#3+\synthesisArcGap{#3}}%
  \draw[#1] ({\synthesisXRadius*cos(\startAngle)},{\synthesisYRadius*sin(\startAngle)})
    arc[start angle=\startAngle,end angle=\endAngle,
        x radius=\synthesisXRadius pt,y radius=\synthesisYRadius pt];}
\newcommand{\synthesisCommonPositions}[1][-100]{%
  \path[use as bounding box] (-234,#1) rectangle (234,90);
  \coordinate (generator) at ({\synthesisXRadius*cos(145)},{\synthesisYRadius*sin(145)});
  \coordinate (screening) at ({\synthesisXRadius*cos(110)},{\synthesisYRadius*sin(110)});
  \coordinate (critic) at ({\synthesisXRadius*cos(70)},{\synthesisYRadius*sin(70)});
  \coordinate (solver) at ({\synthesisXRadius*cos(-90)},{\synthesisYRadius*sin(-90)});
}
\newcommand{\synthesisCommonIcons}{%
  \pic at (generator) {qa generator=qaBlue};
  \pic at (screening) {qa screening=qaCritic};
  \pic at (critic) {qa critic=qaCritic};
  \pic at (solver) {qa search=qaBlue};
}
\newcommand{\synthesisSharedTitles}{%
  \node[role,anchor=south east,text=qaBlue] at (-91.34,38.06) {Generator};
  \node[role,anchor=south east,text=qaCritic] at (-16.8,84.5) {Proposal screening};
  \node[role,anchor=south west,text=qaCritic] at (16.8,84.5) {Quality critic};
  \node[role,anchor=north,text=qaBlue] at (0,-72) {Blind solver};
}
\newcommand{\synthesisOutput}[1]{%
  \node[outcome,anchor=east,text=qaGreen] at (-103,-67) {Accepted QA pair};
  \node[edge text,anchor=north east,text=qaGreen] at (-103,-72) {#1};
}


\newcommand{\synthesisRevisionLabel}{%
  \node[rounded corners=5pt,inner xsep=5.3pt,inner ysep=2.8pt,minimum height=17.7pt,
    draw=qaNeutral!68,line width=.50pt,fill=qaNeutral!3,text=qaNeutral,align=center,font=\sffamily\fontsize{8.2}{9.4}\selectfont] (revision) at (0,0)
    {Return for revision};}
\newcommand{\synthesisRevisionFrom}[2]{\csname returnfrom#1\endcsname}
\newcommand{\returnfromscreening}{\draw[fine return,->,shorten <=10.5pt,shorten >=1pt] (screening) .. controls +(-72:13pt) and +(90:10pt) .. ([xshift=-13.5pt]revision.north);}
\newcommand{\returnfromcritic}{\draw[fine return,->,shorten <=10.5pt,shorten >=1pt] (critic) .. controls +(-108:13pt) and +(90:10pt) .. ([xshift=13.5pt]revision.north);}
\newcommand{\returnfromgraph}{\draw[fine return,->,shorten <=10.5pt,shorten >=1pt] (graph) .. controls +(217:13pt) and +(34:9pt) .. ([xshift=-1.7pt,yshift=7.2pt]revision.east);}
\newcommand{\returnfromsearch}{\draw[fine return,->,shorten <=10.5pt,shorten >=1pt] (search) .. controls +(143:13pt) and +(-34:9pt) .. ([xshift=-1.7pt,yshift=-7.2pt]revision.east);}
\newcommand{\returnfromsolver}{\draw[fine return,->,shorten <=10.5pt,shorten >=1pt] (solver) -- (revision.south);}
\newcommand{\synthesisRevisionToGenerator}{\draw[feedback,shorten <=1.4pt] ([yshift=2pt]revision.west) .. controls + (155:10pt) and + (-58:9pt) .. (-59,24);}

%% file: assets/local_search_environment.tex
\begin{tikzpicture}[synthesis loop,
  heading/.style={role,anchor=west},
  body/.style={detail,anchor=west,align=left},
  key/.style={body,font=\sffamily\bfseries\fontsize{9.4}{11}\selectfont},
  hairline/.style={draw=qaSlate!40,line width=.55pt},
  flow/.style={->,draw=qaRoute,line width=1pt},
  ref id/.style={detail,anchor=west,font=\ttfamily\fontsize{8.3}{9.5}\selectfont,
    text=qaBlue,fill=qaBlue!7,inner xsep=2.4pt,inner ysep=1.35pt}]
  \path[use as bounding box] (0,-20) rectangle (466,150);
  \begin{scope}[shift={(2,122)},draw=qaSlate,line width=.86pt]
    \draw[fill=qaSlate!8] (4,4) rectangle (19,24);
    \draw[fill=white] (2,2) rectangle (17,22);
    \draw[fill=white] (0,0) rectangle (15,20);
    \foreach \y/\len in {15/11.5,11/9,7/11.5,3/7.5} \draw (3,\y)--(\len,\y);
  \end{scope}
  \node[heading,text=qaInk] at (29,140) {Shared corpus};
  \node[body] at (29,125) {Title, URL and full text};
  \node[key] at (154,140) {FineWeb \textnormal{637.9M}\quad+\quad Wikipedia \textnormal{7.18M}};
  \node[body] at (154,125) {About 645 million documents across both sources};
  \node[body,anchor=east] at (465,125) {$\approx$5 TB deployed};
  \draw[hairline] (1,113)--(465,113);

  \node[heading,text=qaBlue] at (1,99) {\texttt{search(query)}};
  \node[heading,text=qaGreen] at (263,99) {\texttt{visit(ref\_id, goal)}};
  \node[body,text=qaSlate,anchor=east] at (465,99) {or use a URL};

  \node[key] at (1,84) {Three BM25 page rankings};
  \path[fill=qaBlue!5,draw=qaSlate!52,line width=.55pt,rounded corners=1.5pt]
    (1,42) rectangle (211,56);
  \foreach \xx/\viewname in {36/Full pages,106/Passages,176/Titles}{
    \node[detail] at (\xx,70) {\viewname};
    \draw[flow] (\xx,63.8)--(\xx,56.3);
  }
  \node[key,anchor=center] at (106,49) {Weighted RRF};
  \draw[flow] (106,41.6)--(106,35.5);
  \node[detail,align=center,anchor=north] (rerank) at (106,33.7)
    {Extract snippets, then rerank with an LLM\\using the agent's search context.};

  \node[key] at (263,78) {Page lookup};
  \node[body] at (263,59) {Read the selected\\page's full text.};
  \draw[flow] (327,78)--(346,78);
  \node[key] at (351,78) {Auxiliary LLM};
  \node[body] (extract) at (351,59) {Extract evidence for\\the agent's goal.};

  \node[key,anchor=center,text=qaBlue] (searchout) at (106,0)
    {Search returns ranked pages};
  \node[body] (fields) at (1,-14) {Each has a title, URL, snippet and ID, e.g.};
  \node[ref id] (example) at ([xshift=3pt]fields.east) {turn47search0};
  \draw[flow,shorten <=1.5pt,shorten >=1.8pt] (rerank.south)--(searchout.north);

  \node[key,anchor=center,text=qaGreen] (visitout) at (364,0)
    {Visit returns evidence for the agent's goal};
  \node[body,anchor=center] at (364,-14) {It also returns a page summary and the source URL.};
  \draw[flow,shorten <=2pt,shorten >=1.8pt]
    (extract.south)--(extract.south |- visitout.north);

  \draw[->,draw=qaBlue!88,line width=1pt,rounded corners=3pt]
    ([xshift=1.5pt]example.east)--(238,-14)--(238,99)--(256,99);
  \node[edge text,text=qaBlue,align=center] at (238,30) {agent selects\\a page by ID};
\end{tikzpicture}%

%% file: assets/evidence_paths_overview.tex
\begin{tikzpicture}[synthesis loop,
  vertex/.style={circle,draw=qaSlate,fill=white,line width=.9pt,inner sep=0pt,minimum size=5.4pt},
  link/.style={->,draw=qaSlate!85,line width=.9pt},
  relation/.style={draw=qaSlate!85,line width=.9pt},
  claim link/.style={->,draw=qaAmber,line width=1.55pt},
  caption line/.style={detail,align=center}]
  \begin{scope}[local bounding box=localpanel]
    \node[circle,fill=qaBlue,inner sep=0pt,minimum size=12pt,
          font=\sffamily\bfseries\fontsize{8}{9}\selectfont,text=white] (anchor) at (45,25) {A};
    \foreach \id/\x/\y in {p1/18/13,p2/69/18,p3/93/30,p4/53/0,p5/81/-2,p6/102/12}
      \node[vertex] (\id) at (\x,\y) {};
    \foreach \src/\dst in {p1/anchor,anchor/p2,p3/p2,anchor/p4,p4/p5,p5/p6,p6/p2}
      \draw[link,shorten >=.6pt] (\src) -- (\dst);
    \node[caption line] at (60,-21)
      {A marks the sampled page (anchor).\\Arrows follow hyperlinks.};
  \end{scope}

  \begin{scope}[local bounding box=claimpanel]
    \foreach \x/\field in {165/Subject,219/Relation,276/Object}
      \node[edge text] at (\x,34) {\field};
    \node[detail,align=center] at (165,15) {George\\Edwards};
    \node[detail,text=qaAmber,font=\sffamily\bfseries\fontsize{8.6}{10.4}\selectfont] at (219,15) {designed};
    \node[detail,align=center] at (276,15) {Fulham\\Town Hall};
    \node[caption line,font=\sffamily\itshape\fontsize{8.6}{10.4}\selectfont] at (225,-21)
      {George Edwards was a British architect\\best known for designing Fulham Town Hall.};
  \end{scope}

  \begin{scope}[local bounding box=evidencepanel]
    \foreach \yy in {5,29}{
      \draw[relation] (326,\yy) -- (374,\yy);
      \foreach \xx in {326,342,358}
        \node[vertex] at (\xx,\yy) {};
    }
    \node[draw=qaInk,fill=qaInk!4,line width=1pt,rounded corners=3pt,
          detail,align=center,inner sep=3pt,anchor=west] (target) at (421,17) {Fulham\\Town Hall};
    \node[vertex] (lowerentity) at (374,5) {};
    \node[circle,draw=qaInk,fill=qaInk,line width=1pt,
          inner sep=0pt,minimum size=5.5pt] (architect) at (374,29) {};
    \node[edge text,text=qaInk,anchor=south] at (374,35) {George Edwards};
    \draw[claim link] (architect.east)--([yshift=4pt]target.west)
      node[pos=.57,above=1.6pt,edge text,fill=none,text=qaAmber] {designed};
    \draw[relation] (lowerentity.east)--([yshift=-4pt]target.west);
    \node[caption line] at (391,-21)
      {Clues from both branches point\\to the same reference answer.};
  \end{scope}

  \draw[forward] (117,16)--(140,16);
  \draw[forward] (298,16)--(316,16);

  \coordinate (headerrow) at (0,59);
  \foreach \panel/\ink/\seclabel/\heading in {
    localpanel/qaBlue/sec:local-wikipedia-graphs/Hyperlink subgraph,
    claimpanel/qaAmber/sec:source-claims/Claim extraction,
    evidencepanel/qaGreen/sec:assembling-evidence-paths/Evidence graph}{
    \node[role,text=\ink,text height=8pt,text depth=2pt]
      at (\panel.center |- headerrow)
      {\hypersetup{linkcolor=\ink}\hyperref[\seclabel]{\S\ref*{\seclabel}\enspace\heading}};
  }
\end{tikzpicture}%

%% file: assets/wikipedia_neighborhood_workflow.tex
\begin{tikzpicture}[synthesis loop,
  page/.style={circle,draw=qaSlate,line width=.85pt,fill=white,inner sep=0pt,minimum size=5pt},
  new page/.style={rectangle,draw=qaGreen,line width=.95pt,fill=qaGreen!12,inner sep=0pt,minimum size=5pt},
  local link/.style={draw=qaSlate!85,line width=.9pt},
  extension/.style={draw=qaGreen,line width=1.15pt},
  stage/.style={role,text height=8pt,text depth=2pt},
  pics/anchor marker/.style={code={
    \node[circle,fill=qaBlue,text=white,inner sep=0pt,minimum size=11pt,
      font=\sffamily\bfseries\fontsize{8}{9}\selectfont] at (0,0) {A};
  }},
  pics/nearby articles/.style={code={
    \coordinate (anchor) at (0,-4);
    \coordinate (games) at (18,8);      %
    \coordinate (abyss) at (22,-4);     %
    \coordinate (dragon) at (40,8);      %
    \coordinate (redfox) at (58,20);     %
    \coordinate (marc) at (58,-4);      %
    \coordinate (david) at (18,-16);       %
    \coordinate (dave) at (40,-16);       %
    \coordinate (hall) at (18,30);        %
    \draw[local link] (hall)--(games)
                      (anchor)--(david)--(dave)--(abyss)
                      (dave)--(dragon)
                      (anchor)--(games)--(dragon)--(abyss)--(anchor)
                      (redfox)--(dragon)--(marc);
    \foreach \id in {games,abyss,dragon,redfox,marc,david,dave,hall}
      \node[page] at (\id) {};
    \pic at (anchor) {anchor marker};
  }}]
  \node[stage,text=qaBlue] at (72,52) {Sample anchors};
  \node[stage,text=qaAmber] at (229,52) {Build the anchor's ego graph};
  \node[stage,text=qaGreen] at (382,52) {Expand the graph};

  \node[detail,anchor=west,font=\sffamily\bfseries\fontsize{8.2}{9.3}\selectfont] at (0,28) {Subject area};
  \node[detail,anchor=west,font=\sffamily\bfseries\fontsize{8.2}{9.3}\selectfont] at (55,28) {Entity type};
  \node[detail,font=\sffamily\bfseries\fontsize{8.2}{9.3}\selectfont] at (126,28) {Articles};
  \draw[draw=qaSlate!38,line width=.5pt] (0,19)--(147,19);
  \node[detail,anchor=west] at (0,5) {Gaming};
  \node[detail,align=left,anchor=west] at (55,5) {Publication\\or media};
  \node[detail,anchor=west] at (0,-19) {Mathematics};
  \node[detail,anchor=west] at (55,-19) {Person};
  \foreach \y in {5,-19}{
    \draw[rounded corners=6pt,draw=qaSlate!48,line width=.7pt]
      (105,\y-6) rectangle (147,\y+6);
    \foreach \x in {111,121,131,141}
      \node[page] at (\x,\y) {};
  }
  \pic at (121,5) {anchor marker};
  \foreach \x in {21,74,126}
    \foreach \y in {-30,-32.4,-34.8}
      \fill[qaSlate!78] (\x,\y) circle[radius=.65pt];

  \draw[forward] (155,1)--(175,1);
  \pic at (201,0) {nearby articles};

  \draw[forward] (280,1)--(301,1);
  \begin{scope}[shift={(322,0)}]
    \draw[extension] (58,20)--(80,20)--(98,8)--(120,8)
                     (80,20)--(98,32)--(98,8)
                     (58,-4)--(76,-16)--(98,-16);
    \pic {nearby articles};
    \foreach \x/\y in {80/20,98/8,120/8,98/32,76/-16,98/-16}
      \node[new page] at (\x,\y) {};
  \end{scope}
\end{tikzpicture}%

%% file: assets/passage_claim_extraction.tex
\begin{tikzpicture}[synthesis loop,
  field/.style={detail,anchor=west},
  heading/.style={role,text height=8pt,text depth=2pt},
  label text/.style={edge text,fill=none,inner sep=0pt,anchor=west},
  match/.style={label text,font=\sffamily\itshape\fontsize{8.1}{9.4}\selectfont}]
  \node[heading,text=qaBlue] at (72,42) {Linking passage};
  \node[heading,text=qaAmber] at (324.5,42) {Extracted claims};
  \node[field] at (0,25) {\textbf{Source page}\enspace Werner Kissling};
  \node[field] at (0,12) {\textbf{Target page}\enspace Johanna Kissling};
  \node[label text] at (0,-4) {Passage};
  \draw[qaBlue!65,line width=1.4pt] (0,-11) -- (0,-31);
  \node[field,align=left] at (6,-21)
    {The 2022 GLEAN exhibition featured\\work by his mother, Johanna Kissling.};
  \draw[forward] (149,-4) -- (179,-4);
  \node[edge text,fill=none] at (164,5) {LLM};

  \foreach \x/\fieldname in {191/Subject,279/Relation,379/Object}
    \node[label text,font=\sffamily\bfseries\fontsize{8.6}{10}\selectfont]
      at (\x,25) {\fieldname};
  \draw[qaSlate!42,line width=.55pt] (191,18) -- (458,18);
  \node[field] at (191,8) {Werner Kissling};
  \node[field] at (279,8) {is the son of};
  \node[field] at (379,8) {Johanna Kissling};
  \node[match] at (191,-2.5) {source};
  \node[match] at (379,-2.5) {target};
  \draw[qaSlate!24,line width=.45pt] (191,-9) -- (458,-9);
  \node[field] at (191,-18) {Johanna Kissling};
  \node[field] at (279,-18) {had work featured in};
  \node[field] at (379,-18) {GLEAN exhibition};
  \node[match] at (191,-28.5) {target};
  \node[match] at (379,-28.5) {other};
\end{tikzpicture}%

%% file: assets/fulham_evidence_paths.tex
\begin{tikzpicture}[synthesis loop,
  entity label/.style={detail,align=center,
    inner xsep=2pt,inner ysep=2pt},
  stage/.style={role,text height=8pt,text depth=2pt},
  graph edge/.style={->,draw=qaAmber,line width=1.1pt,shorten <=2pt,shorten >=2pt},
  source fact/.style={detail,font=\sffamily\itshape\fontsize{8.1}{9.5}\selectfont,
    text=qaSlate,align=center,inner sep=0pt},
  added node/.style={detail,text=qaSlate,inner xsep=2pt,inner ysep=1.6pt,align=center},
  extra/.style={->,draw=qaSlate!72,line width=.85pt,dash pattern=on 2.35pt off 1.85pt,shorten <=1pt,shorten >=1pt},
  extra label/.style={source fact,text=qaSlate!96,font=\sffamily\itshape\fontsize{7.85}{9}\selectfont}]
  \node[stage,text=qaBlue] at (38,57) {Starting entities};
  \node[stage,text=qaSlate] at (204,57) {Intermediate entities};
  \node[stage,text=qaGreen] at (425,57) {Reference answer};

  \node[entity label] (wenham) at (31,24) {John Wenham};
  \node[entity label] (church) at (118,24) {St Paul's Church,\\Hadley Wood};
  \node[entity label] (kingwell) at (206,24) {Albert\\Kingwell};
  \node[entity label] (edwards) at (287,24) {George\\Edwards};
  \node[entity label] (werner) at (31,-10) {Werner Kissling};
  \node[entity label] (johanna) at (118,-10) {Johanna\\Kissling};
  \node[entity label] (banks) at (206,-10) {Violet Banks};
  \node[entity label] (broom) at (287,-10) {Christina\\Broom};
  \node[entity label,font=\sffamily\bfseries\fontsize{10}{11.5}\selectfont,
    draw=qaInk,fill=qaInk!4,line width=.9pt,rounded corners=3pt,
    inner xsep=6pt,inner ysep=5pt] (hall) at (425,7) {Fulham\\Town Hall};

  \foreach \a/\b in {wenham/church,church/kingwell,kingwell/edwards,
                        werner/johanna,johanna/banks,banks/broom}
    \draw[graph edge] (\a.east) -- (\b.west);
  \foreach \row/\offset in {24/5.5,-10/-5.5}
    \draw[graph edge] (306,\row) -- (370,\row) -- ([yshift=\offset pt]hall.west);
  \node[source fact] at (62,39) {served as curate at};
  \node[source fact] at (166,39) {was designed by};
  \node[source fact] at (246,39) {was apprenticed to};
  \node[source fact] at (340,39) {designed};
  \node[source fact] at (76,4) {is the son of};
  \node[source fact] at (162,4) {in GLEAN with};
  \node[source fact] at (250,4) {in GLEAN with};
  \node[source fact] at (343,4) {was photographed at};

  \node[added node] (rita) at (37,-46) {Rita Martin};
  \node[added node] (lallie) at (162,-46) {Lallie Charles};
  \node[added node] (irene) at (413,-46) {Irene Barclay};
  \draw[extra] (rita.east) -- (lallie.west);
  \node[extra label] at (99,-37.5) {worked for her sister};
  \draw[extra] (lallie.east) -- (262,-46) .. controls (278,-46) and (281,-39) .. ([xshift=-6pt]broom.south);
  \node[extra label] at (227,-37.5) {was a contemporary of};
  \draw[extra] ([xshift=6pt]broom.south) .. controls (293,-40) and (298,-46) .. (314,-46) -- (irene.west);
  \node[extra label] at (349,-33.5) {received a blue plaque\\in 2024 alongside};

\end{tikzpicture}%

%% file: assets/loop_a_overview.tex
\begin{tikzpicture}[synthesis loop,paired synthesis routes]
  \synthesisCommonPositions[-110]
  \synthesisRingArc{forward}{145}{110}
  \synthesisRingArc{forward}{110}{70}
  \coordinate (selected) at ({\synthesisXRadius*cos(0)},{\synthesisYRadius*sin(0)});
  \synthesisRingArc{forward}{70}{0}
  \synthesisRingArc{forward}{0}{-90}
  \synthesisRingArc{outer return}{-90}{-215}
  \synthesisRevisionLabel
  \synthesisRevisionFrom{screening}{[xshift=-14pt]revision.north}
  \synthesisRevisionFrom{critic}{[xshift=14pt]revision.north}
  \synthesisRevisionToGenerator
  \draw[feedback] (7,-48) .. controls (51,-44) and (65,17) .. (32,45)
    node[edge text,pos=.35,anchor=east,xshift=8.5pt,align=right,inner xsep=1.4pt,inner ysep=1.1pt]
      {If unsolved,\\review validity};
  \synthesisCommonIcons
  \begin{scope}[shift={(selected)},draw=qaNeutral,line width=.9pt]
    \draw[fill=white] (-4.5,6.4) -- (1.2,6.4) -- (4.8,2.8) -- (4.8,-6.4) -- (-4.5,-6.4) -- cycle;
    \draw (1.2,6.4) -- (1.2,2.8) -- (4.8,2.8);
    \draw (-2.6,-.2) -- (2.5,-.2) (-2.6,-2.8) -- (.8,-2.8);
  \end{scope}
  \synthesisSharedTitles
  \node[detail,anchor=north east,align=right] at (-91.34,35.34)
    {Use clues from the evidence graph\\to draft a question.};
  \node[detail,anchor=north east,align=right] at (-16.8,82.5)
    {Screen drafts for invalid graph references,\\answer leakage, and search shortcuts.};
  \node[detail,anchor=north west,align=left] at (16.8,82.5)
    {Rate the draft using a predefined rubric.};
  \node[role,anchor=south west,text=qaNeutral] at (96.28,3.62) {Selected draft};
  \node[detail,anchor=north west,align=left] at (96.28,0.91)
    {Highest-ranked draft that meets\\the quality criteria.};
  \node[edge text,anchor=east] at (-73,-32) {Solved easily};
  \node[detail,anchor=north,align=center] at (0,-85)
    {Solve from the \textbf{question alone}.};
  \node[detail,anchor=north,align=center] at (0,-96)
    {Revise short failures. If budget permits, review long failures.};
  \draw[->,draw=qaGreen,line width=1pt] (-12.34,-59.81)
    .. controls (-39.5,-62.53) and (-66.66,-65.25) .. (-97,-65.25);
  \synthesisOutput{Correct after sustained search}
\end{tikzpicture}%

%% file: assets/loop_b_overview.tex
\begin{tikzpicture}[synthesis loop,paired synthesis routes]
  \synthesisCommonPositions
  \synthesisRingArc{forward}{145}{110}
  \synthesisRingArc{forward}{110}{70}
  \coordinate (graph) at ({\synthesisXRadius*cos(35)},{\synthesisYRadius*sin(35)});
  \coordinate (search) at ({\synthesisXRadius*cos(-35)},{\synthesisYRadius*sin(-35)});
  \coordinate (audit) at ({\synthesisXRadius*cos(-145)},{\synthesisYRadius*sin(-145)});
  \synthesisRingArc{forward}{70}{35}
  \synthesisRingArc{forward}{35}{-35}
  \synthesisRingArc{forward}{-35}{-90}
  \synthesisRingArc{forward}{-90}{-145}
  \synthesisRingArc{outer return}{-145}{-215}

  \synthesisRevisionLabel
  \synthesisRevisionFrom{screening}{[xshift=-14pt]revision.north}
  \synthesisRevisionFrom{critic}{[xshift=14pt]revision.north}
  \synthesisRevisionFrom{graph}{revision.18}
  \synthesisRevisionFrom{search}{revision.-18}
  \synthesisRevisionFrom{solver}{revision.-90}
  \synthesisRevisionToGenerator
  \node[edge text] at (0,-28.6) {Solved easily};
  \synthesisCommonIcons
  \pic at (graph) {qa graph};
  \pic at (search) {qa target check};
  \pic at (audit) {qa review=qaAmber};
  \synthesisSharedTitles
  \node[detail,anchor=north east,align=right] at (-91.34,35.34)
    {Use clues from the evidence graph\\to draft a question.};
  \node[detail,anchor=north east,align=right] at (-16.8,82.5)
    {Screen drafts for invalid graph references,\\answer leakage, and search shortcuts.};
  \node[detail,anchor=north west,align=left] at (16.8,82.5)
    {Rate the draft using a predefined rubric.};
  \node[role,anchor=south west,text=qaAmber] at (91.34,38.06) {Graph verifier};
  \node[detail,anchor=north west,align=left] at (91.34,35.34)
    {Check each clue against the graph.\\Reconcile independent reviews.\\Return confirmed defects.};
  \node[role,anchor=south west,text=qaAmber] at (91.34,-29) {Search verifier};
  \node[detail,anchor=north west,align=left] at (91.34,-31.72)
    {\textbf{Given the reference answer},\\search for competing answers. Check\\each answer against every clue.};
  \node[detail,anchor=north,align=center] at (0,-85)
    {Solve from the \textbf{question alone}.};
  \node[role,anchor=south east,text=qaAmber] at (-91.34,-29) {Final audit};
  \node[detail,anchor=north east,align=right] at (-91.34,-31.72)
    {Check rivals and defects.\\Hold unresolved cases.};
  \node[edge text,anchor=east] at (-91.34,0) {Revise a confirmed defect};
  \draw[->,draw=qaGreen,line width=1pt] (-71.1,-41.4) .. controls +(-126:11pt) and +(18:10pt) .. (-99,-65.1);
  \synthesisOutput{Reference answer supported, risks resolved}
\end{tikzpicture}%

%% file: assets/policy_guided_training_loop.tex
\begin{tikzpicture}[synthesis loop,
  loop title/.style={role,text=qaInk},
  feedback label/.style={detail,text=qaFeedback,align=left},
  policy return/.style={->,draw=qaFeedback,line width=1.05pt,
    dash pattern=on 3pt off 2pt}]
  \path[use as bounding box] (0,60) rectangle (466,223);

  \begin{scope}[shift={(233,144)}]
    \def\loopX{90}
    \def\loopY{59}
    \foreach \name/\angle in {synthesis/180,pool/90,training/0,attempts/-90}
      \coordinate (\name) at ({\loopX*cos(\angle)},{\loopY*sin(\angle)});
    \foreach \start/\finish/\route in
      {168.5/97.7/forward,82.3/11.5/forward,
       -11.5/-82.3/forward,-97.7/-168.5/policy return}{
      \draw[\route] ({\loopX*cos(\start)},{\loopY*sin(\start)})
        arc[start angle=\start,end angle=\finish,
            x radius=\loopX pt,y radius=\loopY pt];
    }
  \end{scope}

  \pic at (synthesis) {qa generator};
  \node[loop title,text=qaBlue,anchor=east,align=right] at ([xshift=-17pt]synthesis)
    {Task synthesis\\and verification};
  \node[detail,text=qaGreen] at (202,169) {Verified questions};

  \begin{scope}[shift={(pool)},draw=qaGreen,glyph]
    \fill[qaGreen!11] (0,0) circle[radius=9.5pt];
    \draw[fill=white] (-5,3) -- (-5,-3.6) arc (180:360:5pt and 1.7pt)
      -- (5,3);
    \draw[fill=white] (0,3) ellipse[x radius=5pt,y radius=1.7pt];
    \draw (-5,-.2) arc (180:360:5pt and 1.7pt);
  \end{scope}
  \node[loop title,anchor=south] at ([yshift=12pt]pool) {Training task pool};

  \begin{scope}[shift={(training)},draw=qaSlate,glyph]
    \fill[qaSlate!11] (0,0) circle[radius=9.5pt];
    \foreach \y/\knob in {3.6/-2.5,0/2.1,-3.6/-.8}{
      \draw (-5.2,\y) -- (5.2,\y);
      \draw[fill=white] (\knob,\y) circle[radius=1.45pt];
    }
  \end{scope}
  \node[loop title,anchor=west] at ([xshift=17pt]training) {Policy training};
  \node[detail,text=qaBlue] at (270,116) {Updated policy};

  \pic at (attempts) {qa search};
  \node[loop title,anchor=north] at ([yshift=-14pt]attempts) {Search attempts on candidate questions};
  \node[feedback label,anchor=east,align=right] at (150,101)
    {\textbf{Select} challenging questions\\and \textbf{revise} flawed ones.};
\end{tikzpicture}%

%% file: appendix.tex
\section{Related Work}
\label{app:related-work}

\noindent\textbf{Search environments for agent training.}
SearchGym builds a searchable collection of synthetic articles~\citep{zhang-etal-2026-searchgym}, while OpenResearcher supplements a web corpus with pages that support the answers to its training questions~\citep{openresearcher}. DeepResearchGym indexes large web snapshots for reproducible search and page access~\citep{deepresearchgym}, while DR Tulu~2 expands each domain corpus with live web results for subqueries generated from its training questions. DR Tulu~2 evaluates transfer by comparing agents trained with local and live search~\citep{drtulu2}. 

\noindent\textbf{Search agents and task synthesis.}
A question built from several pages may still be easy to solve if a single clue gives away the answer. MiroThinker's WebHop addresses this risk during construction by rewriting revealing clues and checking whether neighboring facts identify the intended target~\citep{miro}. FORT also tests drafts with a search agent and uses its trajectory to revise clues that make the answer too easy to retrieve~\citep{fort}. Solver attempts can also reveal ambiguity, as in REDSearcher, which discards questions when a solver finds another answer that satisfies the stated constraints~\citep{redsearcher}.
Compared with these approaches, our two synthesis loops are tailored for different stages of training, and both of them use feedback from repeated searches in the local environment to identify potential issues and refine questions iteratively.

\noindent\textbf{Self-improvement and adaptive curricula.}
Search Self-play trains a single model to pose and solve search questions, so its performance as a solver can guide the questions it learns to propose~\citep{ssp}. SearchMaster makes this feedback more explicit by scoring a question according to the fewest distinct queries used in a successful attempt~\citep{searchmaster}. Across training rounds, Iris draws demonstrations for supervised fine-tuning from successful searches on questions the current policy solves only intermittently~\citep{iris}. In our loop, the updated policy's search attempts instead guide the selection and revision of questions for the next round of training.

\noindent\textbf{Reinforcement learning for long-horizon agents.}
Search-R1 trains agents to interleave reasoning and retrieval using the correctness of the final answer as its reward~\citep{searchr1}. StepSearch also evaluates individual searches, rewarding information gain and penalizing redundant retrieval~\citep{stepsearch}. As searches grow longer, agents must also learn how to continue an investigation across context windows. ReSum trains agents to resume searching from periodic summaries~\citep{resum}, while Traverse lets the agent decide when to summarize its findings and start a fresh context~\citep{traverse}. Beyond learning when to summarize, an agent can also receive feedback on which evidence it retains during search and which claims it supports in its final report. QUEST grades final reports against task-specific rubrics and checks whether their citations support the claims made~\citep{quest}. SE-Search rewards the agent when its memory covers the reference answer~\citep{sesearch}. In our setting, question synthesis supplies a single checklist of claims for evaluating both the final report and the agent's summaries. Only correct answers earn credit, based on how fully the report explains the listed claims and how well each summary preserves claims supported by the evidence available before compaction.

\section{Local Search Tools and Calibration}
\label{app:local-search-tools-calibration}

\noindent\textbf{Search and visit tools.} In both local training and live evaluation, \mbox{Qwen3.5-35B-A3B}~\citep{qwen35_35b_a3b} reranks results for \texttt{search} and extracts goal-relevant evidence for \texttt{visit}. Each search result has an ID that the agent can pass directly to \texttt{visit}. In \texttt{turn\{X\}search\{Y\}}, \texttt{X} is the turn index and \texttt{Y} is the zero-based position of the result on that turn. For example, \texttt{turn47search0} identifies the first result on turn~47. Table~\ref{tab:search-agent-tools} lists the arguments and outputs of both tools, and Table~\ref{tab:local-query-syntax} illustrates the query syntax supported by local search.

\begin{table}[!htbp]
\centering
\caption{Agent tools for local training and live evaluation.}
\label{tab:search-agent-tools}
\small
\setlength{\tabcolsep}{4pt}
\renewcommand{\tabularxcolumn}[1]{m{#1}}
\begin{tabularx}{\linewidth}{@{}>{\raggedright\arraybackslash}m{\widthof{\texttt{visit(ref\_id, goal)}}}>{\raggedright\arraybackslash}m{0.445\linewidth}>{\raggedright\arraybackslash}X@{}}
\toprule
\textbf{Tool} & \textbf{Input} & \textbf{Returned observation} \\
\midrule
\texttt{search(query)}
  & \texttt{query} (\texttt{list[str]}): one or more queries.
  & Ranked pages with reference IDs, titles, URLs, and snippets. \\
\addlinespace[3pt]
\texttt{visit(ref\_id, goal)}\newline
\texttt{visit(url, goal)}
  & \texttt{ref\_id} (\texttt{list[str]}): IDs returned by \texttt{search}.\newline
    \texttt{url} (\texttt{list[str]}): URLs of pages to visit.\newline
    \texttt{goal} (\texttt{str}): what the agent wants to learn.\newline
    Pass \texttt{goal} and exactly one of \texttt{ref\_id} or \texttt{url}.
  & An auxiliary LLM takes as input the page text and the agent's goal, then returns relevant evidence and a page summary. \\
\bottomrule
\end{tabularx}
\end{table}

\begin{table}[!htbp]
\centering
\caption{Query syntax supported by the local \texttt{search} tool.}
\label{tab:local-query-syntax}
\small
\renewcommand{\tabularxcolumn}[1]{m{#1}}
\begin{tabularx}{\linewidth}{@{}l>{\raggedright\arraybackslash}X@{}}
\toprule
\textbf{Query example} & \textbf{Matching behavior} \\
\midrule
\texttt{Tech Tower architect}
  & A result must match at least one of the three terms. Each matching term contributes to its BM25 score. \\
\addlinespace
\texttt{"Tech Tower" architect}
  & \texttt{Tech} must be immediately followed by \texttt{Tower}. The term \texttt{architect} is optional and contributes to the BM25 score when matched. \\
\addlinespace
\texttt{"Tech Tower" architect site:gatech.edu}
  & The same phrase and keyword rules apply. Only pages on \texttt{gatech.edu} or its subdomains are eligible. The domain filter does not change their BM25 scores. \\
\bottomrule
\end{tabularx}
\end{table}

\noindent\textbf{Passage indexing and retrieval calibration.} The local retriever combines rankings over full pages, passages, and titles. For the passage index, we use up to 512 words per passage with a 128-word overlap. To calibrate retrieval, we replayed live search queries against the local index, using 512 distinct queries for tuning and 3,923 held-out queries for evaluation. The deployed retriever uses a rank constant of \(k=5\) and weights of \(1.0\), \(0.75\), and \(0.75\) for full pages, passages, and titles, respectively. Across the held-out queries, the live results contained 4,607 query--page pairs in which the page was annotated as supporting the answer to the original question. We counted a pair as recovered when the local top ten for that query included the page before LLM reranking. Full-page BM25 recovered 3,089 pairs (67.1\%), and rank fusion recovered 3,404 (73.9\%).

\begin{figure}[!tbp]
\centering
\renewcommand{\sfdefault}{lmss}
\input{assets/synthesis_loop_styles}
\input{assets/live_local_search_comparison}
\caption{Illustration of the top five live and local search results for the same query. The introduction (A) ranks first live and second locally. The contents page (B) ranks third in both. Highlights mark shared wording. Titles are abbreviated and ellipses mark omissions.}
\label{fig:live-local-search-comparison}
\end{figure}
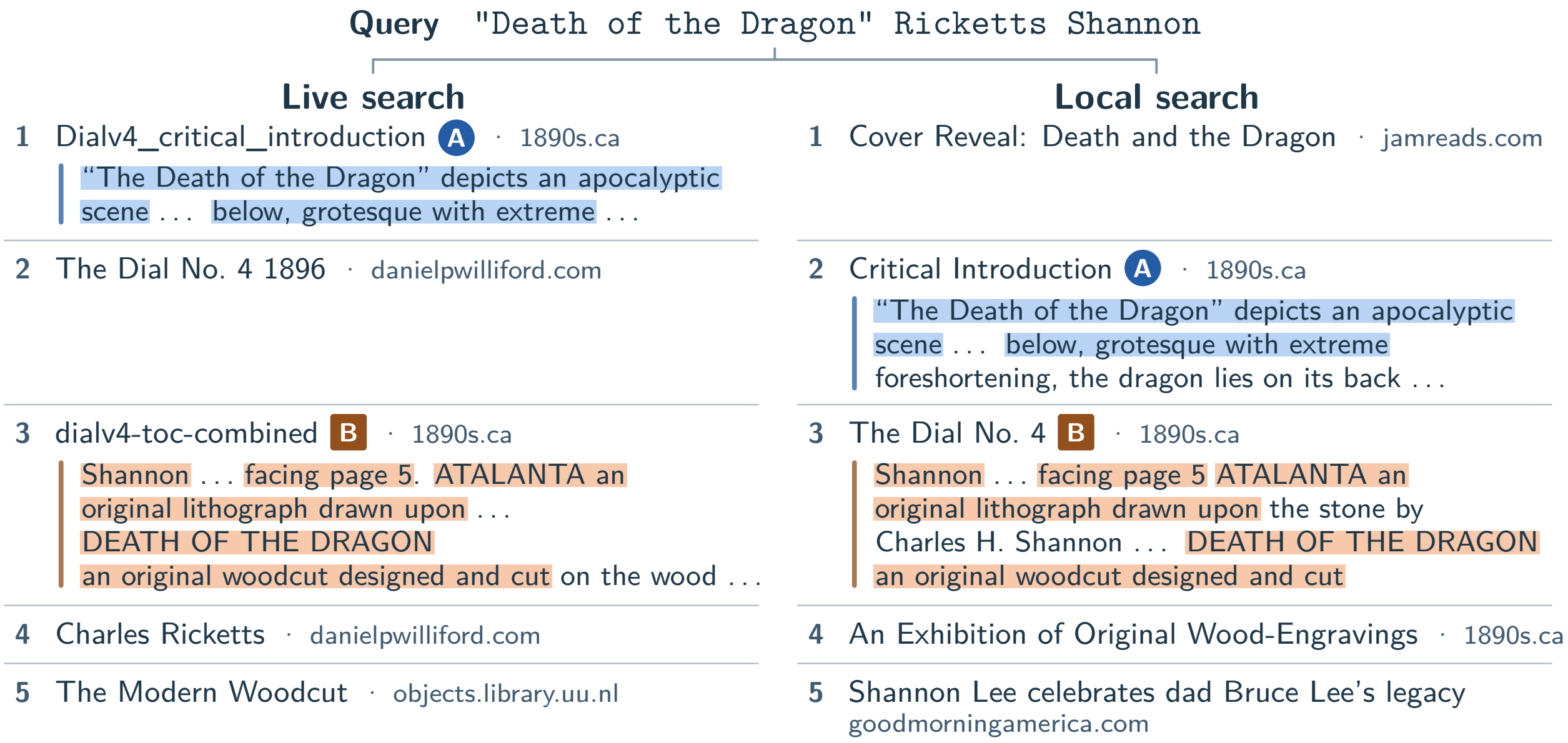

\noindent\textbf{Snippet calibration.} To assess the snippets shown with search results, we compared the local and live snippets for each of 500 query--URL pairs. A frontier-scale LLM judge saw the query and both snippets without their source labels and chose the more relevant snippet or recorded a tie. We used these preferences to tune the BM25 scoring window and the maximum excerpt length. With a 64-word window and a 48-word excerpt limit, the judge preferred the local snippet in 240 comparisons and the live snippet in 255, with five ties. The local win rate among non-tied comparisons was \(240/495=48.5\%\).

\section{Evidence Graph Construction Details}
\label{app:wiki-sampling}
We construct hyperlink subgraphs from a shared pool of pages in the May 1, 2026 English Wikipedia dump~\citep{enwiki20260501}. We exclude disambiguation pages and require each page to have a Wikidata item, a short description, body text, and at least one incoming or outgoing hyperlink whose surrounding passage is available on the source page. Table~\ref{tab:wiki-graph-sampling-settings} gives the sampling and claim extraction settings, and Table~\ref{tab:wiki-selected-anchor-types} shows the resulting distribution of anchor types.

\begin{table}[H]
\centering
\caption{Settings for constructing hyperlink subgraphs and extracting factual claims. Hops can follow incoming or outgoing hyperlinks.}
\label{tab:wiki-graph-sampling-settings}
\small
\renewcommand{\arraystretch}{1.1}
\begin{tabularx}{\linewidth}{@{}>{\raggedright\arraybackslash}p{.22\linewidth}>{\raggedright\arraybackslash}X@{}}
\toprule
\textbf{Stage} & \textbf{Procedure} \\
\midrule
Page filters & Across Wikipedia articles, keep pages at or above the 5th percentile in length and between the 5th and 85th percentiles in both incoming and outgoing link counts (excluding self-links). Exclude pages above the 85th percentile for either May 2026 pageviews or incoming clickstream counts~\citep{wikimediaClickstream,wikimediaMonthlyPageviews}. \\
Anchor eligibility & An LLM assigns each page an entity type and up to three subject areas from its title and short description. Of 4,086,897 pages, 3,904,762 described a named entity or group and received at least one subject-area label with medium or high overall classification confidence. \\
Anchor sampling & Grouping eligible pages by subject area and entity type yielded 724 nonempty groups. We sampled up to 100 pages from each group with a fixed random seed (42). Merging pages sampled from more than one group left 37,009 distinct anchors. \\
Eligible hyperlinks & Follow hyperlinks in article prose. Exclude self-links and links in tables, lists, references, and external-link sections. \\
Ego graph expansion & Collect all eligible pages within three hops of each anchor to form its ego graph. Expand only ego graphs with at least two pages and fewer than 1,266 (the 95th percentile of ego graph size). Sample paths to more distant pages, aiming for 5,000 pages per expanded subgraph. \\
Subgraph selection & Of the 28,282 expanded hyperlink subgraphs, keep those with a high-confidence anchor, at least 500 pages, and a count of distinct linked page pairs strictly between the 25th and 95th percentiles across all expanded subgraphs. Select 5,000 of these subgraphs across anchor types and subject areas for claim extraction. In the selected subgraphs, expansion increased the median distance from the anchor to its farthest page from 3 to 12 hops. \\
Claim extraction & For each hyperlink occurrence, extract up to three factual claims supported by its source passage. When the same hyperlink occurrence appears in several subgraphs, reuse its claims. \\
\bottomrule
\end{tabularx}
\end{table}

\begin{table}[!htb]
\centering
\caption{Anchor entity types in the 5,000 hyperlink subgraphs selected for claim extraction. Each subgraph counts once. The final category groups the remaining concrete entity types.}
\label{tab:wiki-selected-anchor-types}
\small
\begin{tabular*}{\linewidth}{@{}l@{\extracolsep{\fill}}rr@{\hspace{1.5em}}l@{\extracolsep{\fill}}rr@{}}
\toprule
\textbf{Anchor type} & \textbf{Count} & \textbf{\%} & \textbf{Anchor type} & \textbf{Count} & \textbf{\%} \\
\midrule
Person & 1,000 & 20.0 & Software or website & 200 & 4.0 \\
Place & 750 & 15.0 & Biological taxon & 175 & 3.5 \\
Creative work & 500 & 10.0 & Law, policy, or case & 150 & 3.0 \\
Organization & 500 & 10.0 & Award or honor & 125 & 2.5 \\
Event & 375 & 7.5 & Vehicle, vessel, or aircraft & 125 & 2.5 \\
Built structure or infrastructure & 325 & 6.5 & Chemical or material & 100 & 2.0 \\
Product or artifact & 250 & 5.0 & Group of people & 100 & 2.0 \\
Publication or media & 225 & 4.5 & Other concrete entities & 100 & 2.0 \\
\bottomrule
\end{tabular*}
\end{table}

\subsection{Answer and path selection}
\label{app:evidence-path-settings}

For each eligible answer entity (Section~\ref{sec:assembling-evidence-paths}), we count the distinct articles in a hyperlink subgraph that link to its page and whose linking passages document a relationship between the two entities. We retain candidates with two to ten such articles. If an answer qualifies in several subgraphs, we keep the one with the most qualifying articles and break ties deterministically.

We sample paths to each selected answer with a target mix of 50\% four-hop, 35\% five-hop, and 15\% six-hop paths, counting the final link to the answer.
We retain the qualifying one-hop links even when they lie outside the selected paths.
From each non-answer page on these links or paths, we explore up to two hops in either direction and add up to four new links per starting page. Each added link must connect two non-answer pages whose subjects are related by a claim in the linking passage.
Each retained graph must be connected, contain at least ten claims, and include paths from at least four distinct starting pages with at least two distinct final links to the answer.

\section{Search Task Synthesis Settings and Decision Rules}
\label{app:synthesis-decisions}

\noindent\textbf{Shared screening and quality criteria.} Each draft must cite at least two paths in the evidence graph that together cover at least two distinct starting pages. To screen for search shortcuts, we issue up to eight BM25 queries derived from the draft. We reject the draft if any top-ten result names the answer page or a page one hop from it in the graph. The critic rates writing style, answer concealment, clarity and alignment, constraint difficulty, and support for the clues in the cited passages. Both loops use Qwen3.8-27B for all LLM modules that operate without search tools.

\noindent\textbf{High-throughput loop.} From four screened drafts, the critic selects the highest-ranked one rated \emph{excellent} on all five criteria. The blind solver makes one attempt on that draft. Fewer than 50 tool calls (\texttt{search} and \texttt{visit} combined) trigger revision regardless of the answer. With at least 50 calls, a correct answer leads to acceptance. An incorrect answer after at least 50 calls can send the draft to the verification-guided loop's candidate pool, but only if independent critic reviews unanimously judge the draft valid with high confidence.

\noindent\textbf{Verification-guided loop.} Here the critic rates one draft at a time. Clue support must be \emph{excellent}, and every other rating must be \emph{excellent} or \emph{minor revision}. After graph and search verification, the blind solver has up to two attempts on the same wording. If no blind attempt succeeds, at least one must have proposed an alternative answer for the draft to qualify. An independent audit must then verify that the reference answer satisfies every clue and identify at least one clue that rules out each proposed alternative under the same reading of the question.

\section{Training Settings and Diagnostics}
\label{app:training-settings-diagnostics}

\noindent\textbf{Supervised fine-tuning.} We used a subset of the internal evaluation set to select the teacher's compaction prompt based on answer accuracy. We fine-tuned the policy for one epoch on successful teacher trajectories, dropping the final incomplete batch (Table~\ref{tab:sis-training-recipe}). Validation loss fell from 0.440 to 0.303.

\noindent\textbf{Checklist construction and reward evaluation.} Qwen3.8-27B constructed the checklists and judged answer correctness, claim coverage, and claim retention. In five independent passes, the model identified claims from the evidence graph needed to justify the reference answer. We kept claims selected in at least three passes and removed incidental details. The resulting checklists were fixed before RL and hidden from the agent. In round~1, the median checklist contained 16 claims. A report received credit for a claim if at least two of three judgments found that the report explicitly stated or directly entailed it. At compaction step \(t\), a claim entered \(E_t\) only if both judgments found sufficient evidence in the prior notes and subsequent tool results. Two further judgments assessed the new notes. If either found that the notes preserved the claim, it entered \(N_t\).

\noindent\textbf{RL rollout and update settings.} We set temperature and top-\(p\) to 1 and allowed up to 32,768 generated tokens per model call. During the first 500 agent steps, reaching 150,000 context tokens after a tool response triggered compaction. After step 500, reaching the same threshold required a final answer. Each rollout was limited to 1,000 steps. Table~\ref{tab:sis-training-recipe} gives the context limits and asynchronous training settings. To compute token log probabilities, the learner replayed the expert assignments recorded during rollout with the router frozen. The loss was averaged over all age-eligible assistant tokens, including those assigned zero weight by IcePop.

\begin{table}[H]
\small
\captionsetup{font=small,skip=4pt}
\centering
\caption{Training settings for SFT and both rounds of RL. We train all three stages in NeMo RL using distributed Muon with weight decay 0.1. SFT warms up from \(10^{-6}\) for 60 updates, then decays to \(10^{-6}\) on a cosine schedule. RL uses a constant learning rate in both rounds.}
\label{tab:sis-training-recipe}
\begin{tabular}{@{}lrrr@{}}
\toprule
 & SFT & RL round 1 & RL round 2 \\
\midrule
Trajectories per update & 64 & 128 & 256 \\
Peak learning rate & \(10^{-5}\) & \(2\times10^{-6}\) & \(2\times10^{-6}\) \\
Training sequence limit (tokens) & 262,144 & 262,144 & 262,144 \\
RL rollout context limit (tokens) & \multicolumn{1}{c}{---} & 182,768 & 182,768 \\
Optimizer updates & 600 & 150 & 50 \\
\midrule
\multicolumn{4}{@{}l}{\textit{Asynchronous RL}} \\
Rollouts per question & \multicolumn{1}{c}{---} & 4 & 8 \\
Minimum ready groups to begin gradient computation & \multicolumn{1}{c}{---} & 8 & 8 \\
Maximum dispatch lead (batches) & \multicolumn{1}{c}{---} & 4 & 2 \\
Maximum concurrent trajectories & \multicolumn{1}{c}{---} & 320 & 320 \\
Maximum token age (policy versions) & \multicolumn{1}{c}{---} & 8 & 4 \\
\bottomrule
\end{tabular}
\end{table}

\begin{figure}[H]
\centering
\includegraphics[trim=23bp 0 0 0,clip,width=\linewidth]{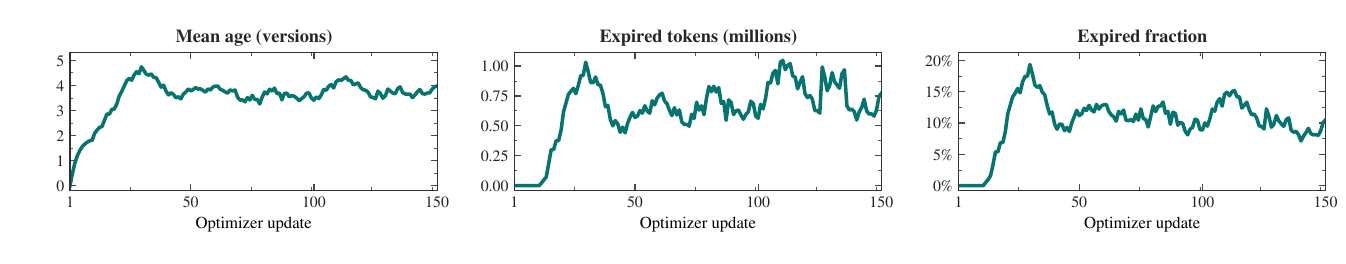}
\caption{Token age before masking in the first RL round. The panels show mean token age, the number of tokens older than eight policy versions, and their share of sampled assistant tokens at each update.}
\label{fig:sis-rl-token-age}
\end{figure}

\noindent\textbf{Training diagnostics.} Among trajectories that triggered compaction, the mean number of compactions rose from 2.2 in round~1 to 4.6 in round~2. In Figure~\ref{fig:sis-rl-rounds}a, we average outcome reward over all attempts in each update and claim coverage over scored reports. Claim retention is the fraction of established claims preserved in the new notes, pooled across compactions. For the compaction loss \(L\), we divide the number of lost claims at each compaction by the full checklist size and average these fractions within each trajectory (Section~\ref{sec:search-trajectory-rewards}). In round~1, 11.75\% of sampled assistant tokens exceeded the age limit of eight policy versions and were excluded from the loss (Figure~\ref{fig:sis-rl-token-age}).

\section{Additional Live Web Search Results}
\label{app:additional-live-results}

Table~\ref{tab:search-agent-results} uses published results for SearchArt-27B~\citep{searchart}, Nex-N2.5-mini~\citep{nex25mini}, standard BigBang-V1~\citep[Table~1]{bigbangv1}, multi-agent LEAD-RL~\citep[Table~1]{leadrl}, Inkling 2 Mini with compaction~\citep{inkling2mini}, and Sage-A1.5 without orchestration on BrowseComp~\citep[Tables~1 and~4]{sagea15}. For Nex-N2-mini, BrowseComp and WideSearch scores come from its model card~\citep{nexn2}, while HLE and DeepSearchQA use scores reproduced in the XYZ-Aquila report, which also provides all four XYZ-Aquila-mini results~\citep[Table~2]{xyzaquila}. Table~\ref{tab:frontier-live-results} draws on AREX~\citep{arex} and the Kimi (\href{https://huggingface.co/moonshotai/Kimi-K2.6#3-evaluation-results}{K2.6}, \href{https://huggingface.co/moonshotai/Kimi-K3}{K3}), \href{https://openai.com/index/introducing-gpt-5-5/}{GPT-5.5}, and \href{https://assets.claude.com/c5fbac3f0b1280a933ebd26d3cb8bb9f5bdeaf48.pdf}{Claude Opus 5} reports, with Claude Fable~5's BrowseComp and HLE scores taken from the Opus~5 system card. The Kimi K3.1 Pro card supplies BrowseComp and full-set HLE for GPT-6 Astra and Claude Opus~5.5, and full-set HLE for Claude Fable~5.1 and GLM-5.3~\citep{kimi_k31_pro}. The Seed2.1 Pro card provides its BrowseComp and text-only HLE scores~\citep[Table~11]{seed21_model_card}. For GLM-5.3-Flash, BrowseComp comes from \href{https://research.nvidia.com/labs/nemotron/files/NVIDIA-Nemotron-3.5-Super-and-Lightning-Technical-Report.pdf#page=23}{NVIDIA} and full-set HLE from \href{https://huggingface.co/zai-org/GLM-5.3-Flash/blob/main/.eval_results/GLM-5.3-Flash.yaml}{Z.ai}. \href{https://ai.meta.com/static-resource/muse-spark-1-1-evaluation-report/#page=101}{Meta} and \href{https://assets.claude.com/78073f739564e986ff3e28522761a7a0b4484f84.pdf#page=47}{Anthropic} report DeepSearchQA for Muse Spark~1.1 and Claude Opus~4.5, respectively. WideSearch sources include Kimi K2.6 and the Qwen (\href{https://huggingface.co/Qwen/Qwen3.5-397B-A17B}{3.5}, \href{https://huggingface.co/Qwen/Qwen3.8-2.4T-A95B-FP8}{3.8}) and Tencent (\href{https://huggingface.co/tencent/Hy3-preview}{Hy3 preview}, \href{https://huggingface.co/tencent/Hy3}{Hy3}, \href{https://huggingface.co/tencent/Hy4-preview}{Hy4 preview}) evaluations.

\begin{table}[H]
\centering
\caption{Live web search results (\%) for the systems in Figure~\ref{fig:browsecomp-comparison} and additional baselines. HLE scores marked with \(f\) use the full set. All others use the text-only split.}
\label{tab:frontier-live-results}
\small
\setlength{\tabcolsep}{3pt}
\begin{tabular*}{\linewidth}{@{\extracolsep{\fill}}lrrrr@{}}
\toprule
\textbf{System} & \textbf{BrowseComp} & \textbf{HLE} & \textbf{DeepSearchQA} & \textbf{WideSearch} \\
\midrule
Claude Fable 5 & 87.4 & 63.9\textsuperscript{f} & 94.2 & 81.2 \\
Claude Fable 5.1 & -- & 65.6\textsuperscript{f} & -- & -- \\
Claude Mythos 5 & 88.0 & -- & -- & -- \\
Claude Opus 4.5 & -- & -- & 80.0 & -- \\
Claude Opus 4.6 & 83.7 & 53.1\textsuperscript{f} & 91.3 & 77.2 \\
Claude Opus 4.7 & 79.3 & 54.7\textsuperscript{f} & 89.1 & -- \\
Claude Opus 4.8 & 84.3 & 57.9\textsuperscript{f} & 93.1 & 72.9 \\
Claude Opus 5 & 90.8 & 64.7\textsuperscript{f} & 95.0 & 84.0 \\
Claude Opus 5.5 & 90.8 & 67.7\textsuperscript{f} & -- & -- \\
Claude Sonnet 4.6 & -- & 49.0\textsuperscript{f} & -- & -- \\
DeepSeek-V4-Flash & 73.2 & 45.1 & 90.6 & 74.3 \\
DeepSeek-V4-Pro & 83.4 & 48.2 & 88.7 & 75.7 \\
DeepSeek-V4.1-Flash & -- & 63.9\textsuperscript{f} & -- & -- \\
GLM-5.1 & 79.3 & 52.3 & 89.1 & 76.1 \\
GLM-5.3 & -- & 62.5\textsuperscript{f} & -- & 83.2 \\
GLM-5.3-Flash & 86.6 & 55.3\textsuperscript{f} & -- & -- \\
GPT-5 Pro & -- & -- & 79.0 & -- \\
GPT-5.4 & 82.7 & 52.1\textsuperscript{f} & 78.6 & -- \\
GPT-5.5 & 84.4 & 52.2\textsuperscript{f} & 95.5 & 80.0 \\
GPT-5.5 Pro & 90.1 & 57.2\textsuperscript{f} & -- & -- \\
GPT-5.6 Luna & 83.3 & -- & -- & -- \\
GPT-5.6 Sol & 90.4 & 58.0\textsuperscript{f} & -- & 86.3 \\
GPT-5.6 Terra & 87.5 & -- & -- & -- \\
GPT-6 Astra & 91.5 & 57.2\textsuperscript{f} & -- & -- \\
Kimi K2.5 & 74.9 & 50.2\textsuperscript{f} & 89.0 & 72.7 \\
Kimi K2.6 & 83.2 & 54.0\textsuperscript{f} & 92.5 & 80.8 \\
Kimi K3 & 91.2 & 56.0\textsuperscript{f} & 95.0 & 81.0 \\
MiniMax M3 & 83.5 & -- & -- & -- \\
Muse Spark 1.1 & -- & -- & 84.9 & -- \\
Muse Spark 1.3 & -- & -- & 90.3 & -- \\
Muse Spark Open & -- & 61.0\textsuperscript{f} & -- & -- \\
Qwen3.5-35B-A3B & 61.0 & 47.4 & 68.5 & 57.1 \\
Qwen3.5-397B-A17B & 78.6 & 48.3 & 82.1 & 74.0 \\
Qwen3.8-Max & -- & 56.2\textsuperscript{f} & -- & 81.9 \\
Seed2.1 Pro & 86.2 & 55.7 & -- & -- \\
Tencent Hy3 & 84.2 & 53.2 & 91.0 & 76.4 \\
Tencent Hy4 & -- & 59.1\textsuperscript{f} & -- & -- \\
\midrule
\textbf{Cirrus-Search-35B} & 85.6 & 55.4 & 88.0 & 79.5 \\
\textbf{Cirrus-Search-35B-M} & 89.1 & 59.4 & 90.9 & -- \\
\bottomrule
\end{tabular*}
\end{table}

%% file: assets/live_local_search_comparison.tex
\definecolor{snippetBlue}{HTML}{B9D3F5}
\definecolor{snippetAmber}{HTML}{F7C8AA}
\newcommand{\highlightphrase}[2]{%
  \begingroup
  \setbox0=\hbox{#2}%
  \leavevmode\rlap{\kern-.35pt\raisebox{-.22ex}[0pt][0pt]{%
    \color{#1}\rule{\dimexpr\wd0+.7pt\relax}{1.79ex}}}%
  \box0\endgroup}
\begin{tikzpicture}[synthesis loop,
  title text/.style={detail,anchor=base west,font=\sffamily\fontsize{9.2}{10.4}\selectfont},
  site text/.style={detail,anchor=base west,text=qaSlate,font=\sffamily\fontsize{8}{9.2}\selectfont},
  rank/.style={detail,anchor=base east,text=qaSlate,font=\sffamily\bfseries\fontsize{8.6}{10}\selectfont},
  quote/.style={detail,anchor=north west,align=left,font=\sffamily\fontsize{8.8}{10.2}\selectfont},
  letter/.style={inner sep=0pt,minimum size=11pt,text=white,font=\sffamily\bfseries\fontsize{7.9}{9}\selectfont}]
  \node[detail,font=\sffamily\fontsize{10}{12}\selectfont] at (232,0)
    {\textbf{Query}\quad\texttt{\char34 Death of the Dragon\char34\ Ricketts Shannon}};
  \draw[draw=qaSlate!65,line width=.75pt] (232,-6.7)--(232,-10)
    (111,-14)--(111,-10)--(347,-10)--(347,-14);
  \node[role,text=qaInk] at (111,-21) {Live search};
  \node[role,text=qaInk] at (347,-21) {Local search};

  \newcommand{\rowrule}[1]{\draw[draw=qaSlate!40,line width=.45pt] (0,#1)--(227,#1);}
  \newcommand{\result}[3]{%
    \node[rank] at (8,#1) {#2};
    \node[title text] (pagetitle) at (15,#1) {#3};
    \coordinate (entrytail) at (pagetitle.base east);}
  \newcommand{\markpage}[3]{%
    \node[letter,#1,fill=#2,anchor=west] (tag) at ([xshift=3pt]pagetitle.east) {#3};
    \coordinate (entrytail) at (tag.east |- pagetitle.base);}
  \newcommand{\site}[1]{%
    \node[site text] at ([xshift=3.5pt]entrytail) {\textperiodcentered\hspace{3pt}#1};}
  \newcommand{\snippet}[4]{%
    \draw[draw=#2!77,line width=1.45pt] (17,#1)--(17,#1-#3);
    \node[quote] at (23,#1) {#4};}

  \begin{scope}
    \result{-36}{1}{Dialv4\_critical\_introduction}\markpage{circle}{qaBlue}{A}\site{1890s.ca}
    \snippet{-42}{qaBlue}{17}{%
      \highlightphrase{snippetBlue}{\textquotedblleft The Death of the Dragon\textquotedblright{} depicts an apocalyptic}\\
      \highlightphrase{snippetBlue}{scene} \ldots{} \highlightphrase{snippetBlue}{below, grotesque with extreme} \ldots{}}
    \rowrule{-64.5}
    \result{-76}{2}{The Dial No.~4 1896}\site{danielpwilliford.com}
    \rowrule{-114}
    \result{-125.5}{3}{dialv4-toc-combined}\markpage{rounded corners=1pt}{qaAmber}{B}\site{1890s.ca}
    \snippet{-131.5}{qaAmber}{37}{%
      \highlightphrase{snippetAmber}{Shannon} .\,.\,.\ \highlightphrase{snippetAmber}{facing page 5}. \highlightphrase{snippetAmber}{ATALANTA an}\\
      \highlightphrase{snippetAmber}{original lithograph drawn upon} \ldots{}\\
      \highlightphrase{snippetAmber}{DEATH OF THE DRAGON}\\
      \highlightphrase{snippetAmber}{an original woodcut designed and cut} on the wood \ldots{}}
    \rowrule{-174.5}
    \result{-186}{4}{Charles Ricketts}\site{danielpwilliford.com}
    \rowrule{-192}
    \result{-203.5}{5}{The Modern Woodcut}\site{objects.library.uu.nl}
  \end{scope}
  \begin{scope}[xshift=239pt]
    \result{-36}{1}{Cover Reveal: Death and the Dragon}\site{jamreads.com}
    \rowrule{-64.5}
    \result{-76}{2}{Critical Introduction}\markpage{circle}{qaBlue}{A}\site{1890s.ca}
    \snippet{-82}{qaBlue}{27}{%
      \highlightphrase{snippetBlue}{\textquotedblleft The Death of the Dragon\textquotedblright{} depicts an apocalyptic}\\
      \highlightphrase{snippetBlue}{scene} \ldots{} \highlightphrase{snippetBlue}{below, grotesque with extreme}\\
      foreshortening, the dragon lies on its back \ldots{}}
    \rowrule{-114}
    \result{-125.5}{3}{The Dial No.~4}\markpage{rounded corners=1pt}{qaAmber}{B}\site{1890s.ca}
    \snippet{-131.5}{qaAmber}{37}{%
      \highlightphrase{snippetAmber}{Shannon} .\,.\,.\ \highlightphrase{snippetAmber}{facing page 5} \highlightphrase{snippetAmber}{ATALANTA an}\\
      \highlightphrase{snippetAmber}{original lithograph drawn upon} the stone by\\
      Charles H. Shannon \ldots{} \highlightphrase{snippetAmber}{DEATH OF THE DRAGON}\\
      \highlightphrase{snippetAmber}{an original woodcut designed and cut}}
    \rowrule{-174.5}
    \result{-186}{4}{An Exhibition of Original Wood-Engravings}\site{1890s.ca}
    \rowrule{-192}
    \result{-203.5}{5}{Shannon Lee celebrates dad Bruce Lee's legacy}
    \node[site text] at (15,-212.5) {goodmorningamerica.com};
  \end{scope}
\end{tikzpicture}%

%% file: main.bib
@article{browsecomp,
  title = {{BrowseComp: A Simple Yet Challenging Benchmark for Browsing Agents}},
  author = {Wei, Jason and Sun, Zhiqing and Papay, Spencer and McKinney, Scott and Han, Jeffrey and others},
  year = {2025},
  journal = {arXiv preprint arXiv:2504.12516},
  doi = {10.48550/arXiv.2504.12516},
}

@inproceedings{browsecompplus,
  title = {{BrowseComp-Plus}: A Fair and Disentangled Evaluation Benchmark for Deep Search Agents},
  author = {Chen, Zijian and Ma, Xueguang and Zhuang, Shengyao and Nie, Ping and Zou, Kai and Sharifymoghaddam, Sahel and Liu, Andrew and Green, Joshua and Patel, Kshama and Meng, Ruoxi and Su, Mingyi and Li, Yanxi and Hong, Haoran and Shi, Xinyu and Liu, Xuye and Oyarhoseini, Hosna and Thakur, Nandan and Zhang, Crystina and Gao, Luyu and Chen, Wenhu and Lin, Jimmy},
  year = {2026},
  booktitle = {Proceedings of the 64th Annual Meeting of the Association for Computational Linguistics (Volume 1: Long Papers)},
  pages = {22349--22370},
  doi = {10.18653/v1/2026.acl-long.1023},
}

@article{fineweb,
  title = {{The FineWeb Datasets: Decanting the Web for the Finest Text Data at Scale}},
  author = {Penedo, Guilherme and Kydlíček, Hynek and Ben Allal, Loubna and Lozhkov, Anton and Mitchell, Margaret and Raffel, Colin and von Werra, Leandro and Wolf, Thomas},
  year = {2024},
  journal = {arXiv preprint arXiv:2406.17557},
  doi = {10.48550/arXiv.2406.17557},
}

@misc{enwiki20260501,
  author = {{Wikimedia Foundation}},
  title = {{English Wikipedia Database Dump}},
  year = {2026},
  note = {Snapshot of May 1, 2026},
  url = {https://dumps.wikimedia.org/enwiki/20260501/},
}

@misc{wikimediaMonthlyPageviews,
  author = {{Wikimedia Foundation}},
  title = {{Monthly Pageview Counts}},
  year = {2026},
  howpublished = {\href{https://dumps.wikimedia.org/other/pageview_complete/monthly/}{Wikimedia data dumps}, May 2026},
}

@misc{wikimediaClickstream,
  author = {{Wikimedia Foundation}},
  title = {{English Wikipedia Clickstream}},
  year = {2026},
  howpublished = {\href{https://dumps.wikimedia.org/other/clickstream/}{Wikimedia data dumps}, May 2026},
}

@article{webgpt,
  title = {{WebGPT: Browser-assisted question-answering with human feedback}},
  author = {Nakano, Reiichiro and Hilton, Jacob and Balaji, Suchir and Wu, Jeff and Ouyang, Long and others},
  year = {2021},
  journal = {arXiv preprint arXiv:2112.09332},
  doi = {10.48550/arXiv.2112.09332},
}

@article{traverse,
  title = {{Traverse: Learning When to Remember, Reset, and Redirect for Long-Horizon Web Search}},
  author = {Ma, Jingyuan and Aster, Lynx and Zhang, He and Song, Siyao and Yuan, Weijie and Zhang, Zhe and Jia, Kai and Sui, Zhifang},
  year = {2026},
  journal = {arXiv preprint arXiv:2609.37082},
  doi = {10.48550/arXiv.2609.37082},
}

@article{searchr1,
  title = {{Search-R1: Training LLMs to Reason and Leverage Search Engines with Reinforcement Learning}},
  author = {Jin, Bowen and Zeng, Hansi and Yue, Zhenrui and Yoon, Jinsung and Arik, Sercan and Wang, Dong and Zamani, Hamed and Han, Jiawei},
  year = {2025},
  journal = {arXiv preprint arXiv:2503.09516},
  doi = {10.48550/arXiv.2503.09516},
}

@article{tongyidr,
  title = {{Tongyi DeepResearch Technical Report}},
  author = {{Tongyi DeepResearch Team} and Li, Baixuan and Zhang, Bo and Zhang, Dingchu and Huang, Fei and Li, Guangyu and Chen, Guoxin and Yin, Huifeng and Wu, Jialong and Zhou, Jingren and others},
  journal = {arXiv preprint arXiv:2510.24701},
  year = {2025},
  url = {https://arxiv.org/abs/2510.24701},
}

@article{deepseekmath,
  title = {{DeepSeekMath: Pushing the Limits of Mathematical Reasoning in Open Language Models}},
  author = {Shao, Zhihong and Wang, Peiyi and Zhu, Qihao and Xu, Runxin and Song, Junxiao and Bi, Xiao and Zhang, Haowei and Zhang, Mingchuan and Li, Y. K. and Wu, Y. and Guo, Daya},
  year = {2024},
  journal = {arXiv preprint arXiv:2402.03300},
  doi = {10.48550/arXiv.2402.03300},
}

@article{drgrpo,
  title = {{Understanding R1-Zero-Like Training: A Critical Perspective}},
  author = {Liu, Zichen and Chen, Changyu and Li, Wenjun and Qi, Penghui and Pang, Tianyu and Du, Chao and Lee, Wee Sun and Lin, Min},
  year = {2025},
  journal = {arXiv preprint arXiv:2503.20783},
  doi = {10.48550/arXiv.2503.20783},
}

@article{icepop,
  title = {{Every Step Evolves: Scaling Reinforcement Learning for Trillion-Scale Thinking Model}},
  author = {{Ling Team} and others},
  year = {2025},
  journal = {arXiv preprint arXiv:2510.18855},
  doi = {10.48550/arXiv.2510.18855},
}

@article{bm25,
  title = {{The Probabilistic Relevance Framework: BM25 and Beyond}},
  author = {Robertson, Stephen and Zaragoza, Hugo},
  year = {2009},
  journal = {Foundations and Trends in Information Retrieval},
  volume = {4},
  number = {1-2},
  pages = {1--174},
  doi = {10.1561/1500000019},
}

@inproceedings{rrf,
  title = {{Reciprocal rank fusion outperforms condorcet and individual rank learning methods}},
  author = {Cormack, Gordon V. and Clarke, Charles L A and Buettcher, Stefan},
  year = {2009},
  booktitle = {Proceedings of the 32nd international ACM SIGIR conference on Research and development in information retrieval},
  pages = {758--759},
  doi = {10.1145/1571941.1572114},
}

@inproceedings{openresearcher,
    title = "{O}pen{R}esearcher: A Fully Open Pipeline for Long-Horizon Deep Research Trajectory Synthesis",
    author = "Li, Zhuofeng  and
      Jiang, Dongfu  and
      Ma, Xueguang  and
      Zhang, Haoxiang  and
      Nie, Ping  and
      Zhang, Yuyu  and
      Zou, Kai  and
      Xie, Jianwen  and
      Zhang, Yu  and
      Chen, Wenhu",
    editor = "Lee, Hung-Yi  and
      Dev, Sunipa  and
      Li, Junyi Jessy  and
      Elliott, Desmond",
    booktitle = "Proceedings of the 2026 Conference on Empirical Methods in Natural Language Processing",
    month = oct,
    year = "2026",
    address = "Budapest, Hungary",
    publisher = "Association for Computational Linguistics",
    url = "https://aclanthology.org/2026.emnlp-main.42/",
    doi = "10.18653/2026.emnlp-main.42",
    pages = "908--937",
    ISBN = "979-8-89176-459-0"
}

@article{iris,
  title = {{Iris: Climbing to the Search Frontier}},
  author = {Ziyuan Liu and Hengqi Liu and Zichuan Wang and Yang Qin and Jiachen Liang and Xu Chu and Shaowei Chen and Yuantao Gu and Zhaokai Luo and Yao Hu and Mu Chuan},
  year = {2026},
  journal = {arXiv preprint arXiv:2609.04304},
  url = {https://arxiv.org/abs/2609.04304},
}

@article{miro,
  title = {{MiroThinker-1.7 \& H1: Towards Heavy-Duty Research Agents via Verification}},
  author = {{MiroMind Team} and S. Bai and L. Bing and L. Lei and R. Li and X. Li and X. Lin and E. Min and L. Su and B. Wang and L. Wang and L. Wang and S. Wang and X. Wang and Y. Zhang and Z. Zhang and G. Chen and L. Chen and Z. Cheng and Y. Deng and Z. Huang and D. Ng and J. Ni and Q. Ren and X. Tang and B. L. Wang and H. Wang and N. Wang and C. Wei and Q. Wu and J. Xia and Y. Xiao and H. Xu and X. Xu and C. Xue and Z. Yang and Z. Yang and F. Ye and H. Ye and J. Yu and C. Zhang and W. Zhang and H. Zhao and P. Zhu},
  year = {2026},
  journal = {arXiv preprint arXiv:2603.15726},
  url = {https://arxiv.org/abs/2603.15726},
}

@article{fort,
  title = {{FORT-Searcher: Synthesizing Shortcut-Resistant Search Tasks for Training Deep Search Agents}},
  author = {Jia Deng and Yimeng Chen and Xiaoqing Xiang and Ziyang Zeng and Shuo Tang and Zhengbo Zhang and Wayne Xin Zhao and Feng Chang and Chuan Hao and Yuan Wei and Ran Tao and Bryan Dai and Ji-Rong Wen},
  year = {2026},
  journal = {arXiv preprint arXiv:2606.12087},
  url = {https://arxiv.org/abs/2606.12087},
}

@article{ssp,
  title = {{Search Self-play: Pushing the Frontier of Agent Capability without Supervision}},
  author = {Hongliang Lu and Yuhang Wen and Pengyu Cheng and Ruijin Ding and Jiaqi Guo and Haotian Xu and Chutian Wang and Haonan Chen and Xiaoxi Jiang and Guanjun Jiang},
  year = {2026},
  journal = {arXiv preprint arXiv:2510.18821},
  url = {https://arxiv.org/abs/2510.18821},
}

@article{searchmaster,
  title = {{SearchMaster: Grounded and Regulated Self-Play for Search Agents}},
  author = {Wentao Tan and Qiong Cao and Jiaqi Wang and Nan Duan},
  year = {2026},
  journal = {arXiv preprint arXiv:2608.01822},
  url = {https://arxiv.org/abs/2608.01822},
}

@article{arex,
  title = {{AREX: Towards a Recursively Self-Improving Agent for Deep Research}},
  author = {Shuqi Lu and Chaofan Li and Kun Luo and Zhang Zhang and Hui Wang and Hongwang Xiao and Lei Xiong and Jiahao Wang and Sen Wang and Xiyan Jiang and Wanli Li and Yuyang Hu and Hongjin Qian and Bingyu Yan and Jianlyu Chen and Ziyi Xia and Yingxia Shao and Kang Liu and Zhicheng Dou and Di He and Chaozhuo Li and Qiwei Ye and Zhongyuan Wang and Zheng Liu},
  year = {2026},
  journal = {arXiv preprint arXiv:2607.21461},
  url = {https://arxiv.org/abs/2607.21461},
}

@inproceedings{learnability,
  title = {{LILO: Learning to Reason at the Frontier of Learnability}},
  author = {Thomas Foster and Anya Sims and Johannes Forkel and Jakob Foerster},
  year = {2025},
  booktitle = {Advances in Neural Information Processing Systems 38},
  url = {https://proceedings.neurips.cc/paper_files/paper/2025/hash/45d5823950cab9a88e10c6e8dbff351c-Abstract-Conference.html},
  doi = {10.52202/085713-1634},
}

@inproceedings{quest,
  title = {{QUEST: Training Frontier Deep Research Agents with Fully Synthetic Tasks}},
  author = {Jian Xie and Tianhe Lin and Zilu Wang and Yuting Ning and Yuekun Yao and Tianci Xue and Zhehao Zhang and Zhongyang Li and Kai Zhang and Yufan Wu and Shijie Chen and Boyu Gou and Mingzhe Han and Yifei Wang and Vint Lee and Xinpeng Wei and Xiangjun Wang and Yu Su and Huan Sun},
  year = {2026},
  booktitle = {Advances in Neural Information Processing Systems},
  url = {https://arxiv.org/abs/2605.24218},
}

@misc{nexn2,
  author = {{Nex AGI}},
  title = {{Nex-N2} Model Card},
  year = {2026},
  url = {https://huggingface.co/nex-agi/Nex-N2-mini},
}

@inproceedings{widesearch,
  title={{WideSearch}: Benchmarking Agentic Broad Info-Seeking},
  author={Ryan Wong and Jiawei Wang and Junjie Zhao and Li Chen and Yan Gao and Long Zhang and Xuan Zhou and Zuo Wang and Kai Xiang and Ge Zhang and Wenhao Huang and Yang Wang and Ke Wang},
  year={2026},
  booktitle={International Conference on Learning Representations},
  url={https://openreview.net/forum?id=Q7YUY7zGkZ}
}

@inproceedings{react,
  title = {{ReAct}: Synergizing Reasoning and Acting in Language Models},
  author = {Shunyu Yao and Jeffrey Zhao and Dian Yu and Nan Du and Izhak Shafran and Karthik Narasimhan and Yuan Cao},
  booktitle = {International Conference on Learning Representations},
  year = {2023},
  url = {https://openreview.net/forum?id=WE_vluYUL-X},
}

@inproceedings{sweagent,
  title = {{SWE-agent}: Agent-Computer Interfaces Enable Automated Software Engineering},
  author = {John Yang and Carlos E. Jimenez and Alexander Wettig and Kilian Lieret and Shunyu Yao and Karthik Narasimhan and Ofir Press},
  booktitle = {Advances in Neural Information Processing Systems},
  volume = {37},
  year = {2024},
  doi = {10.52202/079017-1601},
}

@misc{seed21_model_card,
  title = {{Seed2.1 Model Card: Agentic Intelligence for Productivity}},
  author = {{ByteDance Seed}},
  year = {2026},
  howpublished = {\href{https://lf3-static.bytednsdoc.com/obj/eden-cn/lapzild-tss/ljhwZthlaukjlkulzlp/seed2.1/Seed2_1_Model_Card.pdf}{Model card}},
}

@misc{kimi_k31_pro,
  title = {{Kimi K3.1 Pro}},
  author = {{Moonshot AI}},
  year = {2026},
  howpublished = {\href{https://huggingface.co/moonshotai/Kimi-K3.1-Pro}{Model card}},
}

@misc{qwen35_35b_a3b,
  title = {{Qwen3.5-35B-A3B}},
  author = {{Qwen Team}},
  year = {2026},
  howpublished = {\href{https://huggingface.co/Qwen/Qwen3.5-35B-A3B}{Model card}},
}

@article{deepsearchqa,
  title = {{DeepSearchQA}: Bridging the Comprehensiveness Gap for Deep Research Agents},
  author = {Nikita Gupta and Riju Chatterjee and Lukas Haas and Connie Tao and Andrew Wang and Chang Liu and Hidekazu Oiwa and Elena Gribovskaya and Jan Ackermann and John Blitzer and Sasha Goldshtein and Dipanjan Das},
  journal = {arXiv preprint arXiv:2601.20975},
  year = {2026},
  doi = {10.48550/arXiv.2601.20975},
}

@article{hle,
  title = {{Humanity's Last Exam}},
  author = {Long Phan and Alice Gatti and Ziwen Han and Nathaniel Li and Josephina Hu and others},
  journal = {arXiv preprint arXiv:2501.14249},
  year = {2025},
  doi = {10.48550/arXiv.2501.14249},
}

@inproceedings{min-etal-2019-compositional,
  title = {Compositional Questions Do Not Necessitate Multi-hop Reasoning},
  author = {Min, Sewon and Wallace, Eric and Singh, Sameer and Gardner, Matt and Hajishirzi, Hannaneh and Zettlemoyer, Luke},
  booktitle = {Proceedings of the 57th Annual Meeting of the Association for Computational Linguistics},
  year = {2019},
  pages = {4249--4257},
  doi = {10.18653/v1/P19-1416},
  url = {https://aclanthology.org/P19-1416/},
}

@inproceedings{areal,
  title = {{AReaL}: A Large-Scale Asynchronous Reinforcement Learning System for Language Reasoning},
  author = {Fu, Wei and Gao, Jiaxuan and Shen, Xujie and Zhu, Chen and Mei, Zhiyu and He, Chuyi and Xu, Shusheng and Wei, Guo and Mei, Jun and Wang, Jiashu and Yang, Tongkai and Yuan, Binhang and Wu, Yi},
  booktitle = {Advances in Neural Information Processing Systems},
  volume = {38},
  year = {2025},
  doi = {10.52202/085713-1218},
  url = {https://proceedings.neurips.cc/paper_files/paper/2025/hash/33c00862bfa29ac72ecf630a41e19352-Abstract-Conference.html},
}

@article{searchart,
  author = {Lang Mei and Xiaohan Yu and Chong Chen and Liyan Liu and Xiangnan Chen and Jinchao Ma and others},
  title = {{SearchArt}: Training Long-Horizon Search Agent with Scalable Synthetic and Verified Task},
  journal = {arXiv preprint arXiv:2607.24850},
  year = {2026},
  url = {https://arxiv.org/abs/2607.24850},
}

@misc{inkling2mini,
  author = {{Thinking Machines Lab}},
  title = {{Inkling 2 Mini} Model Card},
  year = {2026},
  url = {https://thinkingmachines.ai/model-card/inkling-2-mini/},
}

@misc{nex25mini,
  author = {{Nex AGI}},
  title = {{Nex-N2.5-mini} Model Card},
  year = {2026},
  url = {https://huggingface.co/nex-agi/Nex-N2.5-mini},
}

@techreport{bigbangv1,
  author = {{The BigBang Team}},
  title = {{BigBang}: Pursuing Open-Ended Intelligence through Self-Evolving Synthesis of Verifiable Frontier Tasks},
  institution = {The Endless Frontier},
  year = {2026},
  url = {https://endlessfrontier.tech/assets/paper.pdf},
}

@article{sagea15,
  author = {Wenjie Lou and Tianshuo Peng and Shiyang Feng and Shengji Tang and Runmin Ma and Ruizhe Chen and others},
  title = {{Sage-A1.5}: From Long-Horizon Execution to Scientific Exploration with Capability Composition},
  journal = {arXiv preprint arXiv:2610.28578},
  year = {2026},
  url = {https://arxiv.org/abs/2610.28578},
}

@article{leadrl,
  author = {Yuyang Wu and Yang Liu and Zequn Xie and Junjie Wang and Dan Yang and Zehao Tan and Ding-Chu Zhang and Junming Yang and Yue Shen and Jian Wang and Jinjie Gu},
  title = {From Delegation to Coordination: Learning Efficient Multi-Agent Deep Research},
  journal = {arXiv preprint arXiv:2611.17041},
  year = {2026},
  url = {https://arxiv.org/abs/2611.17041},
}

@inproceedings{zhang-etal-2026-searchgym,
  title = {{SearchGym}: Bootstrapping Real-World Search Agents via Cost-Effective and High-Fidelity Environment Simulation},
  author = {Zhang, Xichen and He, Ziyi and Zhu, Yinghao and Wu, Sitong and Yu, Shaozuo and Chu, Meng and Zhang, Wenhu and Tan, Haoru and Jia, Jiaya},
  booktitle = {Proceedings of the 64th Annual Meeting of the Association for Computational Linguistics (Volume 1: Long Papers)},
  year = {2026},
  publisher = {Association for Computational Linguistics},
  pages = {18633--18665},
  doi = {10.18653/v1/2026.acl-long.848},
  url = {https://aclanthology.org/2026.acl-long.848/}
}

@techreport{xyzaquila,
  author = {{XYZ Agentic Team}},
  title = {{AI4AI} at Scale: A Full-Pipeline System for Enhancing {LLM} Agentic Capabilities},
  institution = {XYZ AI Lab},
  year = {2026},
  url = {https://xyz-lab.ai/blogs/ai4ai-at-scale/assets/bounded-exploration-ai4ai-system-optimization.pdf},
}

@inproceedings{deepresearchgym,
  title = {{DeepResearchGym}: A Free, Transparent, and Reproducible Sandbox for Deep Research},
  author = {Jo{\~a}o Coelho and Jingjie Ning and Jingyuan He and Kangrui Mao and Abhijay Sai Paladugu and Pranav Setlur and Jiahe Jin and Jamie Callan and Jo{\~a}o Magalh{\~a}es and Bruno Martins and Chenyan Xiong},
  booktitle = {Proceedings of the 2026 International ACM SIGIR Conference on Innovative Concepts and Theories in Information Retrieval},
  year = {2026},
  pages = {34--43},
  doi = {10.1145/3805713.3820409},
  url = {https://doi.org/10.1145/3805713.3820409}
}

@article{drtulu2,
  title = {{DR Tulu 2}: Scaling Simulated Environments for Deep Research Agents},
  author = {Zijian Chen and Gon{\c{c}}alo Faria and Jingming Zhuo and Rulin Shao and Shashank Gupta and Dongfu Jiang and Luke Zettlemoyer and Pang Wei Koh and Noah A. Smith and Faeze Brahman and Pradeep Dasigi and Akari Asai},
  journal = {arXiv preprint arXiv:2612.02821},
  year = {2026},
  url = {https://arxiv.org/abs/2612.02821}
}

@article{redsearcher,
  title = {{REDSearcher}: A Scalable and Cost-Efficient Framework for Long-Horizon Search Agents},
  author = {Zheng Chu and Xiao Wang and Jack Hong and Huiming Fan and Yuqi Huang and Yue Yang and Guohai Xu and Chenxiao Zhao and Cheng Xiang and Shengchao Hu and Dongdong Kuang and Ming Liu and Bing Qin and Xing Yu},
  year = {2026},
  journal = {arXiv preprint arXiv:2602.14234},
  url = {https://arxiv.org/abs/2602.14234}
}

@inproceedings{stepsearch,
  title = {{StepSearch}: Igniting {LLMs} Search Ability via Step-Wise Proximal Policy Optimization},
  author = {Xuhui Zheng and Kang An and Ziliang Wang and Yuhang Wang and Yichao Wu},
  booktitle = {Proceedings of the 2025 Conference on Empirical Methods in Natural Language Processing},
  year = {2025},
  pages = {21805--21830},
  doi = {10.18653/v1/2025.emnlp-main.1106}
}

@article{resum,
  title = {{ReSum}: Unlocking Long-Horizon Search Intelligence via Context Summarization},
  author = {Xixi Wu and Kuan Li and Yida Zhao and Liwen Zhang and Litu Ou and Huifeng Yin and Zhongwang Zhang and Xinmiao Yu and Dingchu Zhang and Yong Jiang and Pengjun Xie and Fei Huang and Minhao Cheng and Shuai Wang and Hong Cheng and Jingren Zhou},
  journal = {arXiv preprint arXiv:2509.13313},
  year = {2026},
  url = {https://arxiv.org/abs/2509.13313}
}

@article{sesearch,
  title = {{SE-Search}: Self-Evolving Search Agent via Memory and Dense Reward},
  author = {Jian Li and Yizhang Jin and Dongqi Liu and Hang Ding and Jiafu Wu and Dongsheng Chen and Yunhang Shen and Yulei Qin and Ying Tai and Chengjie Wang and Xiaotong Yuan and Yabiao Wang},
  journal = {arXiv preprint arXiv:2603.03293},
  year = {2026},
  url = {https://arxiv.org/abs/2603.03293}
}
